\documentclass[letterpaper]{article} 
\usepackage{aaai2027}  
\usepackage[hyphens]{url}  
\usepackage{graphicx} 
\usepackage{natbib}  
\usepackage{caption} 
\usepackage{amsmath}
\usepackage{amssymb}
\usepackage{amsfonts}       
\usepackage{nicefrac}       
\usepackage{booktabs}       
\usepackage{subcaption}
\usepackage{multirow}
\usepackage{xcolor}         
\usepackage[table]{xcolor}
\graphicspath{{plots/}{supplementary_plots/}}     

\title{SoLO: Single-lookahead Latent Humanoid cOntroller for Robust Trajectory Tracking}

\author{
    Yuhao Chen$^{1,\dagger}$,
    Yifeng Xu$^{2,*}$
}
\affiliations{
    $^{1}$University of Waterloo\\
    $^{2}$Independent Researcher\\
    yuhao.chen1@uwaterloo.ca
}

\newif\ifarxiv
\arxivtrue
\ifarxiv\nocopyright\fi
\definecolor{bestbg}{RGB}{217,234,247}
\newcommand{\bst}[1]{\cellcolor{bestbg}#1}

\begin{document}

\maketitle
{\renewcommand{\thefootnote}{}%
\footnotetext{$^{\dagger}$Corresponding author.}%
\footnotetext{$^{*}$Work done while a research intern at the University of Waterloo.}}

\begin{abstract}
Recent advances in latent humanoid control have enabled high-level skills such as playing tennis and soccer, yet trajectory tracking, reproducing a target path at a commanded speed, remains underexplored for latent policies. Existing interfaces either command explicit speeds, which leave the path unspecified and yield jerky corrective motion, or prescribe dense windows of timed waypoints, which over-specify the future motion and produce sliding gaits that break down in sharp, high-speed turns. We propose SoLO, a mid-level controller over a frozen latent skill prior whose entire command is a single lookahead target: one position state expressed relative to the humanoid. How to accelerate, turn, and recover is learned by the policy rather than specified by the planner, and because farther targets induce faster motion, a simple calibrated polynomial mapping from commanded speed to lookahead distance turns the same controller into a speed tracker without retraining. Robustness is injected through training rather than through a richer command: sparse goal-reaching rewards and reference-state initialization over a motion library expose the policy to severely mismatched initial states and goals, from which it learns to resolve them through smooth, natural transitions. On a 50-course benchmark across commanded speeds of $2$--$5\mathrm{m/s}$, SoLO achieves a mean CTE of $0.20\mathrm{m}$ and a $90.6\%$ completion rate, compared with $0.46\mathrm{m}$ and $78.9\%$, respectively, for the dense-window PACER baseline; on 1{,}300 real basketball-player trajectories, it reproduces $96\%$ within a $1\,\mathrm{m}$ corridor across speeds from $0.5$ to $7\,\mathrm{m/s}$, while baselines degrade sharply at speed. Ablations confirm that over-specification hurts: enlarging the observation to a ten-waypoint window substantially degrades performance, and replacing the sparse reward with dense Gaussian shaping degrades high-speed path following, indicating that simplicity itself is what makes the interface robust. Code and project page: \url{https://yhc-1.github.io/SoLO/}.
\end{abstract}

\section{Introduction}

\begin{figure}[t]\centering
\includegraphics[width=\linewidth]{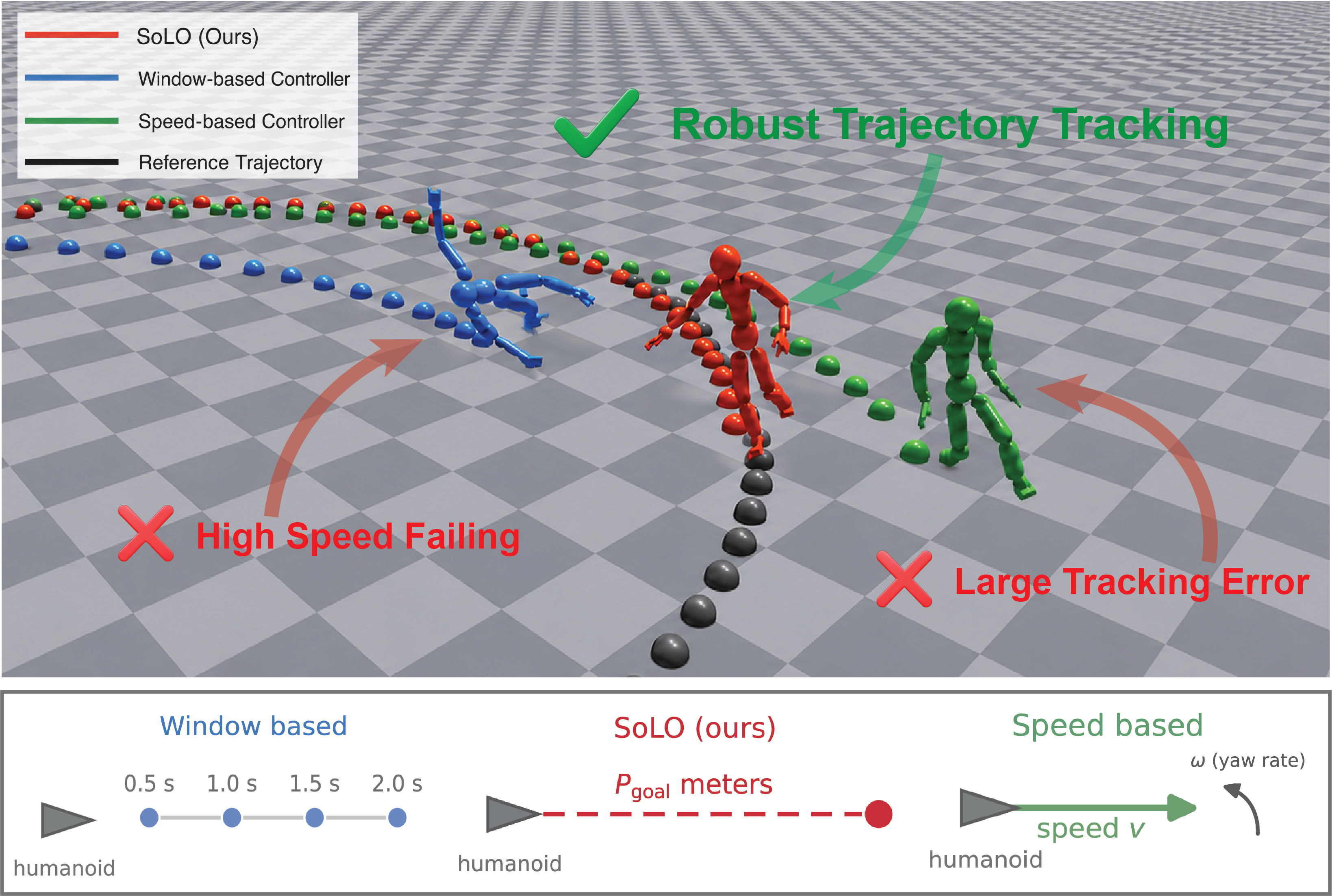}
\caption{\textbf{Failure modes of high-speed trajectory tracking versus SoLO.}
On a sharp turn, an unstable controller falls (\emph{High Speed Failing}),
while a path-underspecified tracker remains upright but drifts from the
reference (\emph{Large Tracking Error}). SoLO (red) stays balanced and on
the trajectory (\emph{Robust Trajectory Tracking}).}
\label{fig:teaser_comparison}
\end{figure}

\begin{figure}[t]\centering
\includegraphics[width=\linewidth]{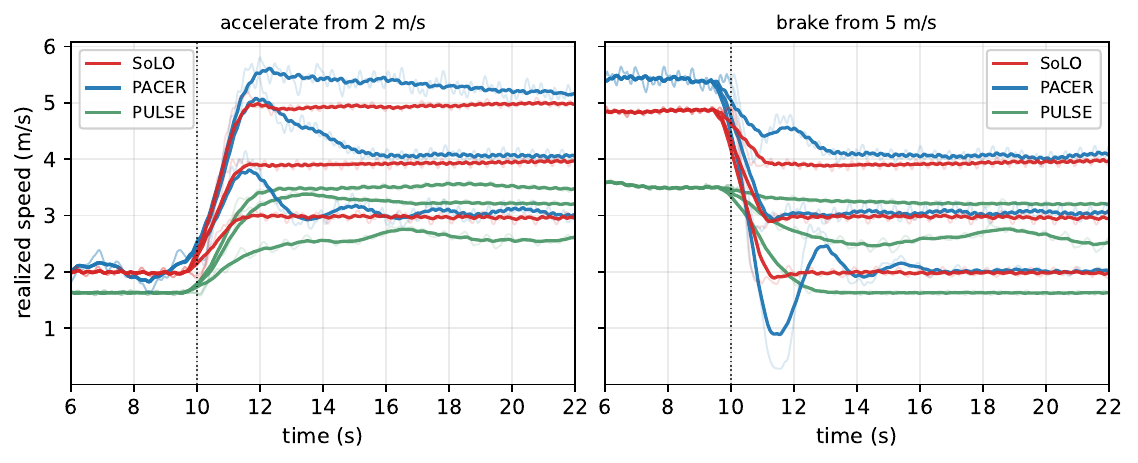}
\caption{\textbf{A single lookahead goal turns one frozen latent controller into
a crisp, retrain-free speed tracker.} Speed step response of the three interface
types on a straight course (command switches at the dotted line; lines are lightly smoothed). \emph{Left:} accelerate
$2\!\to\!\{3,4,5\}$\,m/s; \emph{right:} brake $5\!\to\!\{4,3,2\}$. SoLO (red,
ours) settles fastest to clean, well-separated plateaus at exactly the commanded
speeds; the dense-window baseline (PACER, blue) nearly stops on the hard
brake; the explicit speed-command pipeline (PULSE, green) settles to undershot
levels. }
\label{fig:reaction3}
\end{figure}

Large-scale human motion-capture datasets~\cite{amass} have become a foundation for humanoid control: motions are compressed into a compact latent space~\cite{peng2018deepmimic,peng2021amp,ase,tessler2023calm,yao2022controlvae,pulse}, a low-level (LL) controller learns to reproduce natural movement through latent actions, and reinforcement learning trains high-level (HL) policies that compose these latent skills into demanding tasks such as tennis~\cite{vid2player3d}, basketball~\cite{skillmimic}, boxing and soccer~\cite{luo2024smplolympics,liu2022humanoidfootball}, and grasping~\cite{omnigrasp}.

Yet when these controllers are asked to follow a path accurately at high speed, or to track it on a timing schedule, reliability degrades sharply. Path following requires staying close to a desired geometric path; trajectory tracking additionally requires progressing along it on a commanded speed or timing schedule~\cite{aguiar2005path}. These are the primitives needed to execute motion-planner outputs, reproduce trajectories demonstrated by humans or other agents, and transfer motion across embodiments. Reconstructing a basketball game, for instance, requires each humanoid to match both the spatial path and the timing of the real player at game speeds~\cite{liu2022humanoidfootball,xu2025sportstraj}, through sprints, cuts, and abrupt stops. The core difficulty is achieving responsive changes in speed and heading at high velocities while preserving smooth motion, tracking accuracy, and balance.

We argue that the bottleneck is not the controller itself but the interface through which the planner commands it, and that existing interfaces fail in opposite directions as shown in Figure~\ref{fig:teaser_comparison}. Velocity-command pipelines in the DeepLoco/PULSE lineage~\cite{peng2017deeploco,pulse} command speed and heading but leave the path unspecified: the HL controller must continuously translate spatial and timing errors into new commands, and abrupt command changes yield jerky transitions and accumulated path error. PACER-style methods~\cite{rempeluo2023tracepace,pacerplus} go to the opposite extreme and prescribe the future motion in detail: the policy is conditioned on a dense window of temporally indexed waypoints (typically ten future targets at fixed times), which encodes speed through inter-waypoint displacements and tightly couples the policy to a prescribed schedule. A third option, a single spatial goal, is simpler than both and already appears in goal-conditioned RL~\cite{schaul2015uvfa,andrychowicz2017her} and in methods such as SkillMimic~\cite{skillmimic}, but it has primarily been studied for target reaching and task-specific skill composition rather than as a continuous mid-level interface for robust high-speed path following and timed trajectory tracking.

This paper shows that the minimal interface is not merely sufficient; it is what makes the controller robust. Our framework, \textbf{SoLO}, inserts a mid-level controller between a high-level planner and a frozen latent skill prior, and the entire command at each step is a single state: one lookahead position expressed relative to the humanoid, with no temporal indexing, no waypoint schedule, and no speed command. Everything this one state leaves unsaid, including how to accelerate, decelerate, turn, and recover from errors, is deliberately offloaded to the network and learned during training: a sparse goal-reaching objective~\cite{andrychowicz2017her}, paired with reference-state initialization~\cite{peng2018deepmimic} over a library of in-motion states (here, self-generated motion states rather than mocap frames), exposes the policy to severely mismatched states and goals and forces it to resolve them on its own (Section~\ref{method}).

Speed control follows from a simple calibration: farther lookahead goals induce faster motion, and the measured distance-to-speed profile is smooth enough that a low-order polynomial fit, inverted, converts any commanded speed into a lookahead distance without retraining. The resulting speed controller settles fastest and cleanest compared to other interfaces (Figure~\ref{fig:reaction3}). The interface then composes directly with standard planners, pure pursuit and Stanley feedback for path following~\cite{coulter1992pure,hoffmann2007stanley} and model predictive control for trajectory tracking~\cite{williams2017mppi}.

We demonstrate SoLO on path following and trajectory tracking across the full
range of human locomotion speeds. Across commanded speeds of
$2$--$5\,\mathrm{m/s}$ on a 50-course benchmark, SoLO halves the mean
cross-track error of the dense-window PACER baseline ($0.20$ vs.\
$0.46\,\mathrm{m}$) at a higher completion rate ($90.6\%$ vs.\ $78.9\%$); on
1{,}300 real, speed-balanced basketball-player
trajectories~\cite{xu2025sportstraj} spanning $0.5$ to $7\,\mathrm{m/s}$, it
reproduces $96\%$ within a $1\,\mathrm{m}$ corridor, versus $60\%$ for the
dense waypoint interface and $19\%$ for explicit speed control. Ablations
trace this robustness to minimal specification itself: enlarging the interface
to ten waypoints collapses performance at speed, and replacing the sparse
reward with dense Gaussian shaping~\cite{ng1999shaping} collapses high-speed
path following.

Our contributions are as follows:
\begin{itemize}
\item \textbf{A single-spatial-goal interface with calibrated speed control.}
One lookahead position state, with no temporal indexing, waypoint schedule, or
velocity command; its smooth distance-to-speed profile is inverted into a
calibrated speed controller without retraining.

\item \textbf{A training recipe that injects robustness into the minimal
interface.} A sparse goal-reaching reward, a distance-graded arrival
threshold, and speed-balanced reference-state
initialization from a library of self-generated motions together teach the transitions and recoveries that the single command
leaves unspecified.

\item \textbf{Extensive experimental validation.} On a challenging 50-course
path following benchmark and 1{,}300 real basketball-player
trajectories~\cite{xu2025sportstraj}, SoLO outperforms temporal-window and
speed-command interfaces by large margins, and ablations confirm that
over-specifying the goal degrades performance and over-specifying the reward
degrades high-speed path following.
\end{itemize}

\section{Related Work}
\label{related_work}

\paragraph{Latent skill priors for humanoid control.}
A dominant paradigm compresses large motion-capture datasets into a reusable
low-level skill space and trains high-level policies on top of it.
ASE~\cite{ase} learns a continuous latent skill embedding via adversarial
imitation; PULSE~\cite{pulse} distills a universal motion representation from
AMASS~\cite{amass} (cleaned via PHC~\cite{phc}) into a variational latent space
on which high-level skills train faster and move more naturally; later variants
reshape the latent space itself with a structured spherical
latent~\cite{tan2026spherical} or hierarchical stacks of residual
decoders~\cite{zhu2026motionpyramid}. Reinforcement learning composes such
priors into demanding tasks such as tennis~\cite{vid2player3d},
basketball~\cite{skillmimic}, boxing and soccer~\cite{luo2024smplolympics}, and
grasping~\cite{omnigrasp}. Throughout this line of work, however, the emphasis
is on animation realism and motion diversity under task-level objectives (hit,
score, grasp), not on the robustness and spatiotemporal accuracy of trajectory
tracking, which demands highly dynamic, smooth, and fast responses from the
controller. We build directly on PULSE, using its frozen VAE as the low-level
decoder; our contribution is not the prior but the interface above it.

\paragraph{Interfaces for trajectory following.}
The closest prior art conditions the policy on a temporal window of future
waypoints. PACER~\cite{rempeluo2023tracepace}, PACER+~\cite{pacerplus}, and
GPC~\cite{shi2026gpc} all share this design: with a $0.5$\,s spacing and a
window of ten, the controller must arrive at each waypoint at $0.5$\,s,
$1.0$\,s, $1.5$\,s, and so on, and the training reward sums Gaussians on the
distance to each time-stamped target, so the policy learns to execute a highly
specified trajectory sequence. PACER+ inherits PACER's trajectory mechanism
unchanged. Diffuse-CLoC~\cite{huang2025diffusecloc} likewise pursues look-ahead
root path following, but via guided diffusion rather than a single-goal 
RL interface.

\paragraph{Velocity- and goal-conditioned interfaces.}
The main alternative commands the low level with a target velocity: PULSE
trains an RL policy for velocity tracking over its own prior,
MaskedMimic~\cite{maskedmimic} and TokenHSI~\cite{pan2025tokenhsi} expose
flexible conditioning (masked targets, tokenized tasks) that can include
velocity or positional goals, and GPC generates speed-controlled motion
autoregressively in a GPT style.
UniPhys~\cite{wu2025uniphys} reaches speed tracking through a diffusion
policy over the same PULSE decoder, enabling text-instruction guidance, but its
iterative denoising at inference is too slow for dynamic, continuous target
control. All such commands under-specify the path: the high
level must continuously translate spatial error into new commands, inducing
abrupt transitions and accumulating tracking error along curves.
Finally, single spatial goals, i.e., goal-reaching, appear in
goal-conditioned RL~\cite{andrychowicz2017her} and in SkillMimic~\cite{skillmimic},
where a high-level controller steers frozen interaction skills toward
task-level targets such as a dribbling location. None uses the single goal as a
continuous mid-level interface whose target moves along the path at every
control step ($30$\,Hz). Such a goal is not automatically robust: trained
without our reference-state library, it barely completes a course at speed
(Table~\ref{tab:recipeabl}), and a time-indexed window trained with the same
recipe collapses (Table~\ref{tab:ifdensity}). Injecting the
robustness that lets a single goal drive extended, high-speed path following
and schedule tracking is precisely the challenge we address.

\paragraph{Classical path following and trajectory tracking.}
Pure pursuit~\cite{coulter1992pure} and Stanley
control~\cite{hoffmann2007stanley} steer a vehicle toward a lookahead point on
a reference path, and recent humanoid work adapts such trackers with contact-informed constraints
that suppress foot-slip drift~\cite{delia2025stabilizing}. For timed trajectory
tracking we additionally use model predictive path integral (MPPI)
control~\cite{williams2017mppi}, a sampling-based receding-horizon planner
that searches over speed-command sequences against the timed reference. Our high-level planners are direct adaptations of these classical trackers,
replacing the steering command with anchor placement; the novelty is running
them above a learned latent-skill policy with no retraining, which the
single-goal interface makes possible because the policy never has to match a
temporal schedule.

\section{Method}
\label{method}

\begin{figure}[t]
  \centering
  \includegraphics[width=\linewidth]{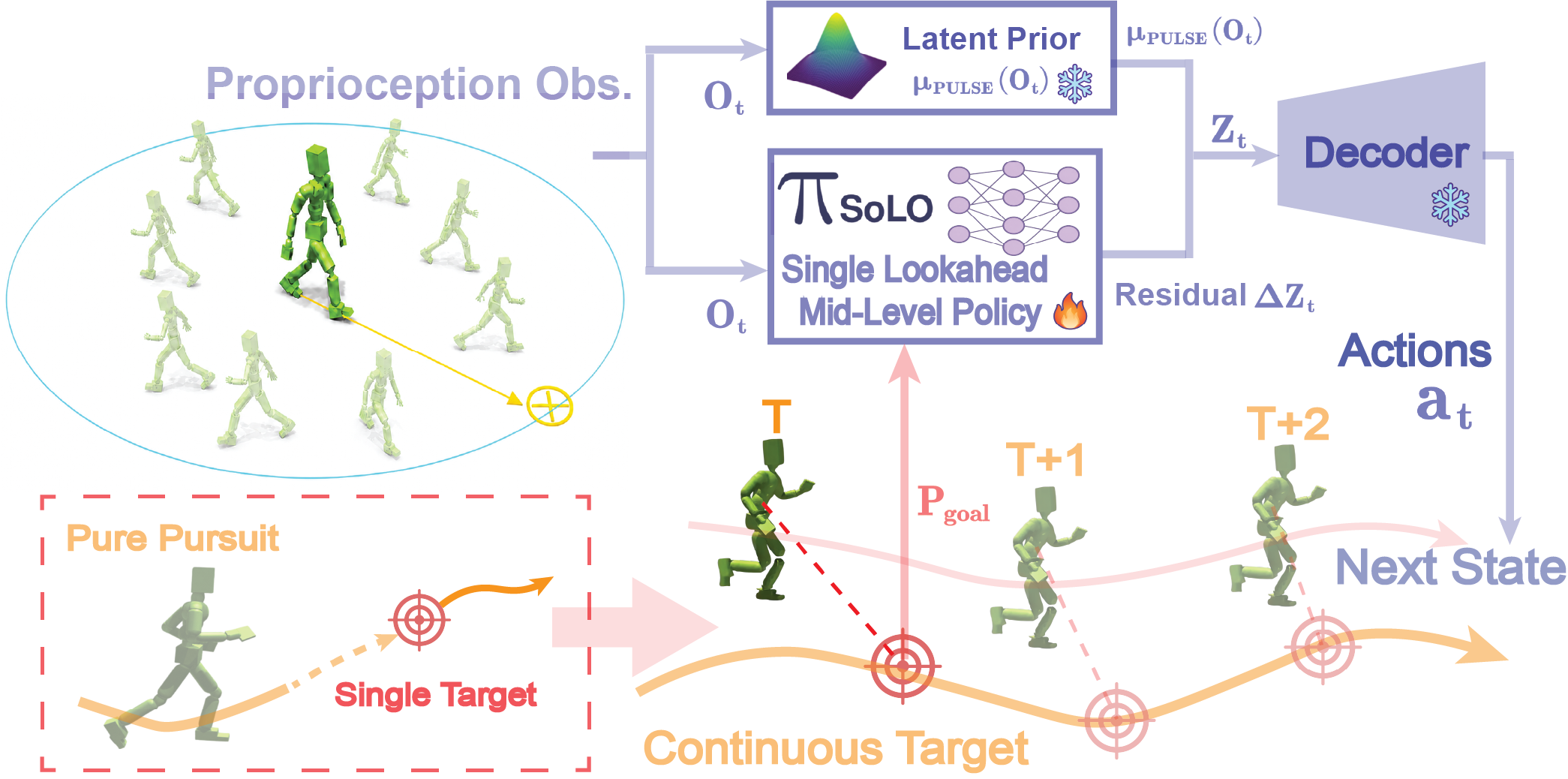}
\caption{\textbf{Overview of SoLO.} A classical high-level planner (e.g., pure
  pursuit) places a single lookahead target $P_{goal}$ on the reference path.
  The trainable mid-level policy $\pi_{\mathrm{SoLO}}$ takes proprioception
  $O_t$ and $P_{goal}$ and predicts a residual $\Delta z_t$ over the frozen
  PULSE latent mean $\mu_{\mathrm{PULSE}}(O_t)$; the resulting latent $z_t$ is
  decoded by a frozen low-level network into joint actions $a_t$ that advance
  the humanoid to the next state. SoLO is trained only to reach a single static
  target, yet at inference the planner slides $P_{goal}$ continuously along the
  path, and chasing this moving target yields robust, smooth trajectory
  tracking without retraining.}
  \label{fig:main_arch}
\end{figure}

Our goal is a controller that follows an arbitrary path at a commanded speed
and composes with high-level (HL) planners it was never co-trained with
(Figure~\ref{fig:main_arch}). SoLO organizes control into three tiers: an HL
planner reads the reference path and places a single target anchor; our
mid-level policy, the contribution of this paper, consumes that anchor and
outputs an action in a latent skill space; and a frozen latent skill prior
decodes the latent into joint-level actuation. This section defines the
single-goal interface and the sparse-reward task that trains it
(Section~\ref{sec:interface}), the reference-state library that injects
robustness at speed (Section~\ref{sec:rsi}), and the classical planners the
frozen interface composes with at inference (Section~\ref{sec:hl}).

\subsection{Preliminaries: Latent Skill Control}
We build on a frozen latent skill prior~\cite{pulse}, trained once on a large
motion corpus~\cite{amass} and held fixed. The prior maps a latent, together
with the current humanoid state, to joint-level actuation, and it constrains the
humanoid to natural, human-like movement: the mid-level policy acts in the
prior's latent space, and every latent decodes to a plausible motion. This
confinement to the manifold of natural motion is what allows training with a
sparse reward (Section~\ref{sec:reward}). The prior supplies only the motion
space, however; a policy must still be trained on top of it for any downstream
task, including trajectory tracking.

\subsection{The Implicit Interface: A Single Lookahead Goal}
\label{sec:interface}
The mid-level policy observes its proprioceptive self-state (joint positions and
velocities, root orientation, linear and angular root velocities) and a single
target position state, expressed in its root frame as a $4$D goal vector: the
$x$, $y$ offset of the goal together with its distance and heading.

\paragraph{Training task.}\label{sec:reward}
Because a humanoid's speed is physically bounded, progress on a long path is
local: a long trajectory can be followed greedily by repeatedly reaching a
nearby target, so we train the mid-level policy on exactly this primitive.
Given the current root
position $\mathbf{p}_0$ and velocity $\mathbf{v}_0$, and a target
$\mathbf{P}_{\text{goal}}$, the policy seeks a control sequence that drives the
agent to the target,
\begin{equation}
  \pi^\star = \arg\min_{\pi}\; T
  \quad \text{s.t.} \quad
  \lVert \mathbf{p}_T - \mathbf{P}_{\text{goal}} \rVert < \delta,
  \label{eq:primitive}
\end{equation}
i.e., reach the target (within radius $\delta$) in as few steps $T$ as the body
allows. We do not prescribe the path taken between $\mathbf{p}_0$ and
$\mathbf{P}_{\text{goal}}$; the curvature of the realized trajectory emerges
from the dynamics and the initial velocity (Figure~\ref{fig:curvature}). In each episode the agent must reach
a goal placed at a random distance $r \in [0.1, 8.0]$\,m and random heading
$\psi \in [-\pi, \pi]$.

\begin{figure}[t]\centering
\includegraphics[width=\linewidth]{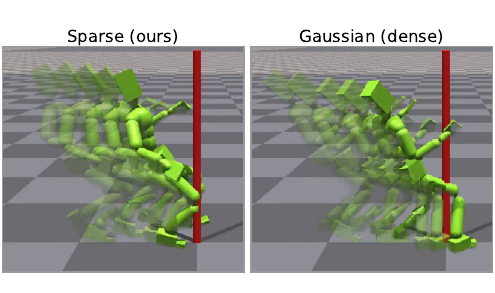}
\caption{\textbf{Dense reward slides into the goal.} Overlaid rollout frames on
a fixed-target reach (red post: goal); identical recipe, reward shape the only
difference. \emph{Sparse (ours)}: the agent runs up and plants a final step.
\emph{Gaussian (dense)}: per-step reward peaks at the target, so the policy
brakes as hard as it can to farm it; the last three poses show the collapsed
stride skating into the post, destabilizing the finish.}
\label{fig:rewardslide}
\end{figure}

\paragraph{From dense to sparse reward.}
The standard reward for this task~\cite{skillmimic, rempeluo2023tracepace,
pacerplus} is a dense per-step Gaussian on distance to the target,
\begin{equation}
  r_t^{\text{dense}} = \exp\!\left(-\beta \lVert \mathbf{p}_t - \mathbf{P}_{\text{goal}} \rVert^2\right).
  \label{eq:dense}
\end{equation}
Its one genuine advantage is optimization: the dense signal provides gradient
everywhere, and trained directly on fixed $7$--$8$\,m targets it converges to
$100\%$ success where the sparse reward never leaves zero; with targets sampled
across the full range $r \in [0.1, 8.0]$\,m, near targets supply the first
reward signal and the sparse reward converges as well. Its cost is reward
hacking under proximity: because Equation~\eqref{eq:dense} pays for \emph{being
near} the target every step, a policy accumulates more return by lingering near
the target than by passing through it. Swapping only our sparse reach reward for
this dense Gaussian makes the mid-level brake as hard as it can into the goal to
farm the reward that peaks there, collapsing its stride into a foot-sliding
skate (Figure~\ref{fig:rewardslide}). We instead use a sparse terminal reward,
\begin{equation}
  r_t =
  \begin{cases}
    +R, & \text{if } \lVert \mathbf{p}_t - \mathbf{P}_{\text{goal}} \rVert < \delta, \\
    0,    & \text{otherwise,}
  \end{cases}
  \label{eq:reward}
\end{equation}
with the episode terminating on success. The reward value $R$ can be any positive number; we use $R{=}100$. This pays only for \emph{arriving and
ending}, so the sole way to score is to run through the target and finish
quickly, selecting for a run-through gait that survives high-speed corners.

\paragraph{A distance-graded arrival threshold.}
The tolerance $\delta$ in Equation~\eqref{eq:reward} must serve two very
different arrivals. A \emph{far} target is crossed at cruise speed and run
through; a coarse fixed $\delta=0.3$\,m is appropriate there. A \emph{close}
target must instead end in a controlled stop, and a fixed tolerance fails it
twice: any target nearer than $\delta$ is ``reached'' at spawn (with
$r_{\min}{=}0.1 < \delta{=}0.3$, $\sim$$2.5\%$ of targets pay $+100$ trivially),
and terminating $0.3$\,m short of a slow target records success mid-stride,
often in single support with a foot in the air, so the sparse reward reinforces
arrivals frozen in unstable postures exactly in the low-speed regime. We
therefore grade the threshold with target distance $r$ to mitigate this issue,
\begin{equation}
  \delta(r) = \delta_{\mathrm{lo}} + (\delta_{\mathrm{base}} -
  \delta_{\mathrm{lo}})\,
  \operatorname{clip}\!\Big(\tfrac{r - r_{\mathrm{lo}}}{r_{\mathrm{hi}} -
  r_{\mathrm{lo}}},\,0,\,1\Big),
  \label{eq:graded-radius}
\end{equation}
with $(\delta_{\mathrm{lo}},\delta_{\mathrm{base}},r_{\mathrm{lo}},
r_{\mathrm{hi}}) = (0.05, 0.3, 0.1, 1.3)$\,m: $5$\,cm precision at the closest
sampled target, interpolating linearly to the base $0.3$\,m at $1.3$\,m and
constant beyond. 

\paragraph{Time budget as a speed lever.}
The episode budget $T_{\max}$ sets the embedded speed: a long budget lets
distant targets be reached at a leisurely pace, a short one forces fast
locomotion. We choose the tightest budget the policy can still satisfy
everywhere,
\begin{equation}
  T_{\max}^{\star} = \arg\min_{T_{\max}}\; T_{\max}
  \quad \text{s.t.} \quad
  \text{success rate}(T_{\max}) = 1,
  \label{eq:budget}
\end{equation}
the smallest budget at which every training target remains reachable. Training
at this boundary embeds maximal speed into the reaching trajectories, which the
lookahead knob scales down at inference as needed. Our concrete choice is $80$
control steps, $\approx 2.7$\,s (Section~\ref{sec:setup}).

\subsection{Initialization: A Reference-State Library for Robustness}
\label{sec:rsi}
\begin{figure}[t]\centering
\includegraphics[width=\linewidth]{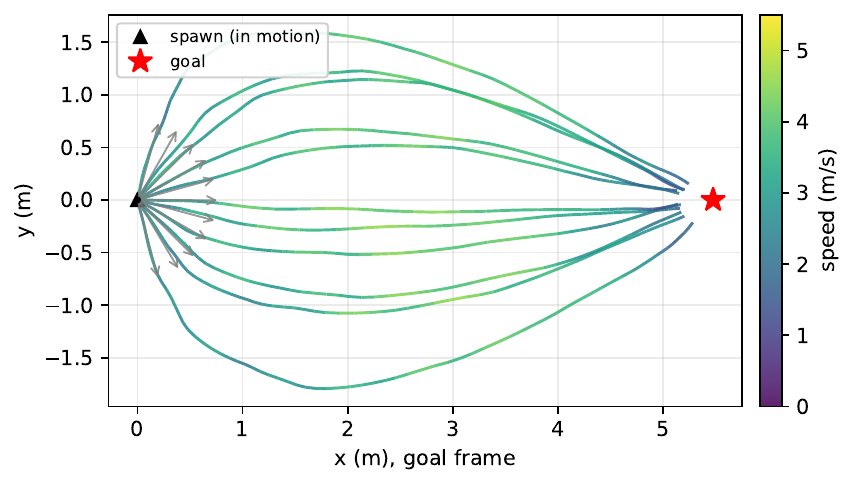}
\caption{\textbf{Emergent curved recovery from our method.}
Speed-colored reach rollouts from a fixed $3.0$\,m/s spawn
across a grid of initial headings. Only a static point
goal is commanded.}
\label{fig:curvature}
\end{figure}

A canonical T-pose reset would suffice to learn reaching, but not to survive it
at speed. We therefore adopt reference-state
initialization (RSI)~\cite{peng2018deepmimic}, but where classical RSI resets to
frames of the mocap clip being imitated, our task has no reference motion, and
a mocap frame carries no guarantee the frozen prior can sustain it. We instead
draw resets from motions generated by policies over the prior itself, so every
initialization is feasible by construction. Goals are sampled independently of
the reset state, so the policy constantly starts mismatched with its target, at
speed, in the wrong direction, and learns the braking, pivoting, and
reacceleration that resolve it; these recoveries trace smooth arcs into the
goal though no curve is ever commanded (Figure~\ref{fig:curvature}).

\paragraph{The library.} We build the library from single-target
\emph{specialist} policies, each trained with the sparse reward
(Eq.~\eqref{eq:reward}) to hold one operating point: cruise speeds and forward
accelerations tiled at $0.5$ resolution up to the frozen prior's feasibility
bound, plus \emph{combination} specialists pairing a position target with a
speed or acceleration target. Pooling their successful trajectories yields
exactly the in-motion states the prior can sustain. 

\paragraph{Speed-balanced sampler.} Every specialist accelerates from rest
to reach its target, so the pooled corpus is dominated by low-speed frames. Uniform draws would start the policy from an accelerating state
most of the time, teaching it to speed up but to cruise and brake poorly,
exactly the asymmetry that hurts on-schedule tracking. We therefore stratify
frames into speed bins and draw uniformly, so slow-cruise
and braking states seed training as often as fast acceleration; this balancing
improves robustness at speed.

\begin{figure}[t]\centering
\includegraphics[width=\linewidth]{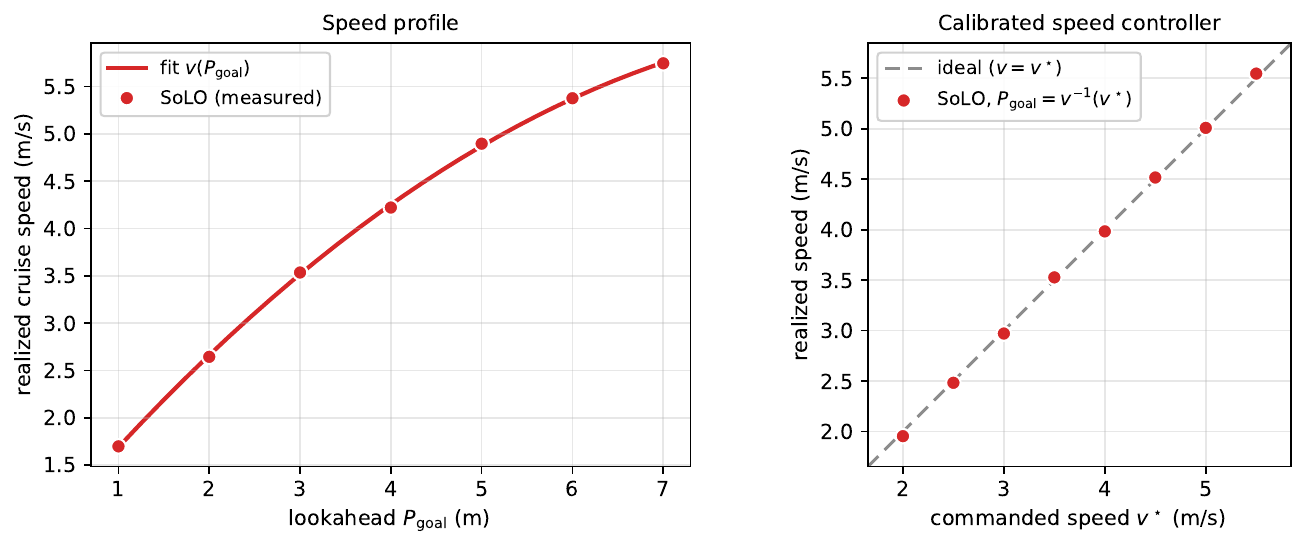}
\caption{Left: Realized cruise speed vs.\ lookahead $P_{goal}$. 
Right: Inverting this map ($P_{goal}{=}v^{-1}(v^\star)$) turns
one anchor knob into a speed controller, with no explicit speed
command and no retraining.}
\label{fig:dsspeed}
\end{figure}

\subsection{High-Level Planners}
\label{sec:hl}
For path following we use a pure-pursuit dispatcher, placing the anchor a fixed
arc length $d_s$ ahead of the agent's projection on the path, with a
Stanley-style correction~\cite{hoffmann2007stanley} that shifts the anchor
against the cross-track error (Section~\ref{sec:pathfollow}). Trajectory
tracking additionally requires commanding a speed, which is emergent in our single look ahead target $P_{goal}$:
the $P_{goal}{\to}$speed map is smooth and tightly calibrated (Figure~\ref{fig:dsspeed}), so we fit it once offline
and invert it, and the planner commands a target speed $v^\star$ by placing the
anchor at $P_{goal}{=}v^{-1}(v^\star)$, turning one frozen checkpoint into a
speed-controllable tracker. Any speed law rides on top; we use Model Predictive Path Integral (MPPI)~\cite{williams2017mppi} to control the tracker.

\section{Experiments}

\subsection{Experimental setup}
\label{sec:setup}

\paragraph{Simulation, prior, and training.} We build on the PULSE
environment: the SMPL humanoid in IsaacGym~\cite{isaacgym}, with the frozen PULSE
VAE as the low-level latent decoder. Every learned mid-level policy is a 3-layer MLP trained with PPO ($1024$ parallel
environments, $1500$ epochs on a single RTX~6000 Ada GPU) and an episode budget of $80$ control steps ($\approx2.7$\,s
at $30$\,Hz). All methods are trained up to $5.5$\,m/s, an upper bound we
determined by training: retraining PACER up to $6$\,m/s does not raise its
realized speed above $5.5$\,m/s, and when commanded $6$--$7$\,m/s, PACER falls,
PULSE stays below $4.6$\,m/s, and SoLO saturates at $5.7$\,m/s. Speeds above
$5.5$\,m/s are therefore extrapolation for all methods. Training cost and inference
latency are reported in the supplement.

\paragraph{Comparison methods: three interface types.} We compare against the
two dominant alternatives in the literature.
\begin{itemize}
\item \textbf{PACER-style: dense multi-waypoint.} A $10$-waypoint
window of the future path, trained with a dense time-indexed tracking reward;
the most common trajectory-tracking interface, giving the low level explicit
preview of the path shape. Its training ranges
are $[0.5,5.5]$\,m/s. It keeps PACER's observation, dense reward, and $4$\,m
termination, but starts episodes from our reference-state library with the
same speed-balanced sampling as SoLO, so the comparison isolates the interface.
\item \textbf{PULSE pipeline: explicit velocity command.} A dedicated low level
trained to track $(v,\omega)$ commands with a dense Gaussian speed-and-yaw-rate
reward, driven by a deterministic pure-pursuit high level. Its training ranges
are $[0.5,5.5]$\,m/s $\times[15,75]^\circ$/s. Its low level keeps PULSE's own
recipe (motion-capture initialization, no library).
\end{itemize}

\paragraph{High-level planners.} For \emph{path following} (geometry only), the
high level projects the agent onto the reference and places the goal a fixed
arc length $d_s$ ahead; the window and PULSE arms receive the same lookahead
through their native interfaces. $d_s$ is the only free knob and sets the
cruise speed. For \emph{trajectory tracking} (where
and when), the reference prescribes vertex $j$ at time $t_j{=}j/30$\,s within a
spatial bound $B$, and the high level plans speed against the schedule using MPPI~\cite{williams2017mppi}. The
planned speed flows through each method's native interface, capped at its
measured realized min-max speed envelope. A per-trajectory
backoff handles failures: after a failed attempt the speed cap is lowered by
$25\%$ (floor $1.2$\,m/s) in a $5$\,m window around the failure point, and
from the fourth attempt on along the full trajectory up to the failure point
($\le6$ attempts, else not clean).

\subsection{Path following at matched speed}
\label{sec:pathfollow}
\begin{figure}[t]\centering
\includegraphics[width=0.82\linewidth]{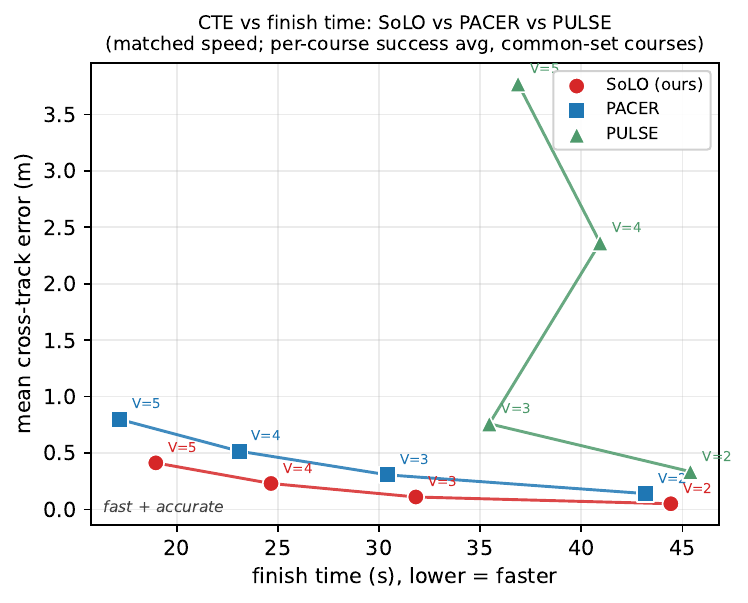}
\caption{CTE vs.\ finish time at matched commanded speed, averaged over the
common set of courses completed by all three methods. Lower-left is better.}
\label{fig:pareto}
\end{figure}

We evaluate on the $50$-course bench: \textbf{geometry} ($25$ closed-form
shapes at $10$\,m scale: polygons, stars, sinusoidal rings, reentrant polygons,
stairs, circles, a rose, and a straight) and \textbf{bezier} ($25$ seeded
random-heading-walk courses mixing tight kinks with $3$--$7$\,m sweeps);
generation details and galleries are in the supplement. For a fair comparison
all interfaces are commanded at the same fixed speed, a time-indexed reference
advancing at $V$ along the path, swept over $V\in\{2,3,4,5\}$\,m/s with the
same Stanley off-path correction. We run $10$ seeds per course and report, over
completing runs ($\ge90\%$ arc, no fall), mean cross-track error (CTE)~\cite{hoffmann2007stanley} and
finish time, tracing a CTE-vs-speed Pareto front per interface
(Figure~\ref{fig:pareto}; Table~\ref{tab:pathfollow}).

\begin{table}[t]\centering\small
\setlength{\tabcolsep}{2.5pt}
\begin{tabular}{l cc@{\hspace{20pt}}cc@{\hspace{20pt}}cc}
\toprule
 & \multicolumn{2}{c@{\hspace{20pt}}}{SoLO (ours)} & \multicolumn{2}{c@{\hspace{20pt}}}{PACER} & \multicolumn{2}{c}{PULSE}\\
$V$ & CTE (m) & compl. (\%) & CTE & compl. & CTE & compl.\\
\midrule
2 & $\mathbf{0.05}$ & $\mathbf{97.4}${\scriptsize$\pm$0.9} & $0.14$ & $93.8${\scriptsize$\pm$2.4} & $0.34$ & $96.0${\scriptsize$\pm$0.0}\\
3 & $\mathbf{0.11}$ & $\mathbf{98.4}${\scriptsize$\pm$0.8} & $0.31$ & $95.8${\scriptsize$\pm$1.9} & $0.72$ & $76.2${\scriptsize$\pm$6.2}\\
4 & $\mathbf{0.23}$ & $\mathbf{95.0}${\scriptsize$\pm$1.8} & $0.53$ & $80.2${\scriptsize$\pm$6.0} & $2.36$ & $91.6${\scriptsize$\pm$1.7}\\
5 & $\mathbf{0.41}$ & $\mathbf{71.4}${\scriptsize$\pm$2.5} & $0.85$ & $45.6${\scriptsize$\pm$9.0} & $3.80$ & $63.2${\scriptsize$\pm$3.7}\\
\bottomrule
\end{tabular}
\caption{Path following at matched commanded speed over the $50$ courses,
$10$ evaluation seeds each: mean CTE over completing runs and completion
(\%, mean$\,\pm\,$std over seeds).}
\label{tab:pathfollow}
\end{table}

\begin{figure}[t]\centering
\includegraphics[width=\linewidth]{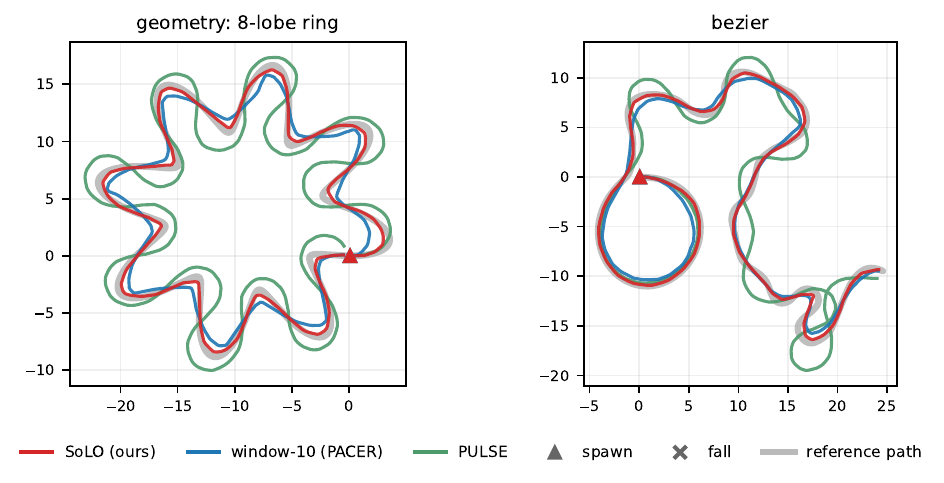}
\caption{Path following at matched speed ($V{=}3$\,m/s).}
\label{fig:qual}
\end{figure}

At every matched speed the single goal tracks $2$--$3\times$ tighter than the
window baseline PACER and completes more courses as speed rises, while PULSE's error
grows several-fold above ours (Table~\ref{tab:pathfollow} and 
Figure~\ref{fig:pareto}); Figure~\ref{fig:qual} shows two qualitative examples.

\subsection{Timed trajectory tracking on basketball trajectories}
\label{sec:basketball}

Root trajectories are usually harvested from capture corpora such as
AMASS~\cite{amass}, but studio sequences are short, bounded by the
capture volume, and dominated by walking, so sustained high speed is rare.
Court-tracking data is the opposite: long, untrimmed, task-driven, and spanning
standing to full sprint within a single possession. Since the references come
from a human body while the follower has different mass, actuation limits and
turning dynamics, this benchmark measures what we care about --- robustly
reproducing a human-generated trajectory on a different embodiment across the
full speed range.
We evaluate on $1{,}300$ \emph{speed-balanced} basketball player root
trajectories (Sports-Traj~\cite{xu2025sportstraj}; $25$\,fps, quality-gated,
resampled to one vertex per control step). Raw court data is skewed toward low
speeds, so an unweighted sample would report little more than walking
performance; we therefore draw exactly $100$ trajectories per $0.5$\,m/s
mean-speed bin from $0.5$ to $7.0$\,m/s. All methods use the same MPPI high level
with corridor bound $B{=}1.0$\,m.

\paragraph{Metrics.}
Our primary metric is the \textbf{clean rate}: the fraction of trajectories
reproduced end to end within the $1$\,m corridor, with every vertex visited, no
excursion, and no fall. It is decisive because it asks whether an interface can
follow the trajectory \emph{at all}. It measures clean completion under a fixed
spatial tolerance, not on-time arrival: timing and spatial accuracy trade off
with speed, since a controller can buy accuracy and robustness by running
slower, so the corridor fixes the tolerance and the MPPI high level plans the
fastest feasible schedule inside it. We report the clean rate on the first
attempt and after backoff (final). We also report per-vertex arrival-time
error $|\Delta t|$ (\emph{when} each vertex was reached) and distance error
$\lVert\mathbf{p}(t_j)-\mathrm{ref}(t_j)\rVert$ (\emph{where} the agent was at
each scheduled time), both on the \emph{common success set} of trajectories
every method reproduced cleanly, so the comparison is not confounded by
differing failure sets.

\begin{table}[t]\centering\footnotesize
\setlength{\tabcolsep}{1.5pt}
\begin{tabular}{@{}l ccc@{\hspace{6pt}}ccc@{}}
\toprule
 & \multicolumn{3}{c@{\hspace{6pt}}}{first attempt clean (\%)} & \multicolumn{3}{c}{final clean (\%)}\\
\cmidrule(lr){2-4}\cmidrule(lr){5-7}
m/s & SoLO & PACER & PULSE & SoLO & PACER & PULSE\\
\midrule
0.5--5.5 & \textbf{65.8}{\tiny$\pm$4.4} & 31.7{\tiny$\pm$1.3} & 8.8{\tiny$\pm$1.3} & \textbf{96.2}{\tiny$\pm$2.1} & 69.7{\tiny$\pm$2.2} & 22.3{\tiny$\pm$4.1}\\
5.5--7.0$^\dagger$ & \textbf{13.3}{\tiny$\pm$4.0} & 2.0{\tiny$\pm$0.7} & 0.1{\tiny$\pm$0.2} & \textbf{95.6}{\tiny$\pm$0.2} & 27.6{\tiny$\pm$1.2} & 9.4{\tiny$\pm$0.7}\\
all & \textbf{53.7}{\tiny$\pm$3.9} & 24.8{\tiny$\pm$1.0} & 6.8{\tiny$\pm$1.0} & \textbf{96.1}{\tiny$\pm$1.6} & 60.0{\tiny$\pm$1.7} & 19.3{\tiny$\pm$3.2}\\
\midrule
attempts & & & & \textbf{2.2}{\tiny$\pm$0.2} & 3.4{\tiny$\pm$0.1} & 3.8{\tiny$\pm$0.0}\\
cap red.\ (\%) & & & & \textbf{20.6}{\tiny$\pm$1.5} & 34.6{\tiny$\pm$0.6} & 46.7{\tiny$\pm$1.5}\\
\bottomrule
\end{tabular}
\caption{Timed trajectory tracking on $1{,}300$ basketball trajectories
($100$ per $0.5$\,m/s bin). Clean: within the $1$\,m corridor at every
vertex, no fall; on the first attempt and after backoff (final). Mean attempts
of clean runs and speed-cap reduction of backed-off runs, all speeds.
Mean$\,\pm\,$std over $3$ evaluation seeds. $^\dagger$Beyond every method's
training range.}
\label{tab:basketball}
\end{table}

\begin{figure}[t]\centering
\includegraphics[width=\linewidth,
    ]{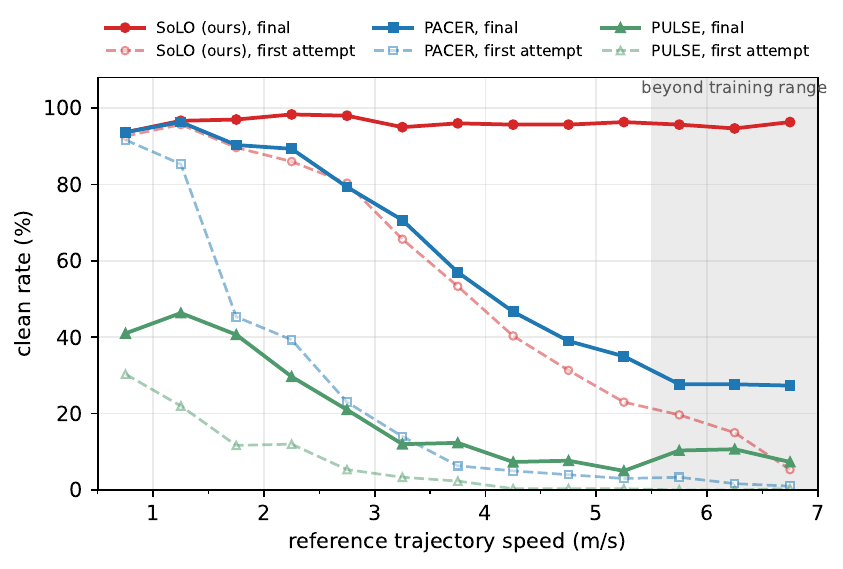}
\caption{Timed trajectory tracking: clean rate per $0.5$\,m/s speed bin
after backoff (solid) and on the first attempt (dashed), mean over $3$
evaluation seeds. Shaded region: beyond every method's training range.}
\label{fig:ontime}
\end{figure}

\begin{figure}[t]\centering
\includegraphics[width=\linewidth]{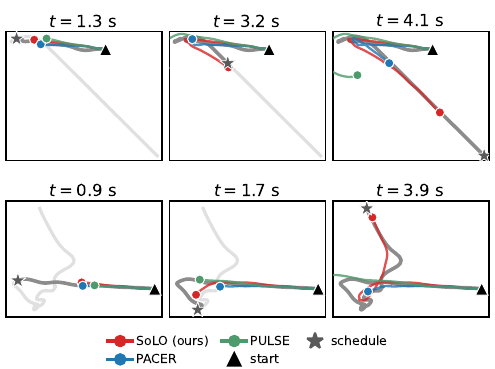}
\caption{Progress snapshots on two long real basketball trajectories. The reference paths are drawn up to the scheduled position. }
\label{fig:qualtraj}
\end{figure}

\paragraph{Results.}
Within the shared training range ($0.5$--$5.5$\,m/s; Table~\ref{tab:basketball}),
the single lookahead goal reproduces $65.8\%$ of trajectories cleanly on the
first attempt and $96.2\%$ after backoff, versus $31.7\%$/$69.7\%$ for the
dense $10$-waypoint window (PACER) and $8.8\%$/$22.3\%$ for the explicit
speed-command pipeline (PULSE). The baselines also pay more for backoff: their clean runs need
$3.4$ and $3.8$ attempts and a $35\%$ and $47\%$ lower speed cap,
against $2.2$ attempts and $21\%$ for SoLO. Above $5.5$\,m/s every method
extrapolates beyond its training range, and these trajectories are completed
mainly by slowing down (SoLO: $13.3\%$ clean on the first attempt, $95.6\%$ final).
Over all $1{,}300$ trajectories SoLO is $96.1\%$ clean, versus $60.0\%$ and
$19.3\%$, and stays at least $93\%$ clean in every speed bin while the
baselines degrade sharply with speed (Figure~\ref{fig:ontime}). On the trajectories all three methods
reproduce cleanly (on average $235$ of the $1{,}300$, mostly at low speed),
arrival-time error is $0.84$/$0.88$/$1.17$\,s and distance error
$1.36$/$1.44$/$1.82$\,m for SoLO/PACER/PULSE. SoLO alone reproduces
$1{,}249$ of the $1{,}300$ cleanly (PACER $780$, PULSE $251$), with
arrival-time error $1.11$\,s and distance error $1.92$\,m over its own clean
runs. Results per speed bin are in the supplement.
The separation is thus not precision on easy trajectories but control
robustness at speed. Figure~\ref{fig:qualtraj} gives two qualitative examples.

\subsection{Ablations}
\label{sec:ablations}

\paragraph{Interface: the single goal is load-bearing.} We ablate encoding
(our sparse $4$D goal vs.\ PACER's dense per-step reward) and target count
(single lookahead vs.\ $10$-waypoint window), holding the prior, PPO settings,
training budget, and library initialization fixed (Table~\ref{tab:ifdensity}).
SoLO and window-10 (PACER) are averaged over $10$ evaluation seeds for path
following and $3$ for basketball, as in Tables~\ref{tab:pathfollow}
and~\ref{tab:basketball}; the other rows use one seed.
The single goal combined with our recipe is the only cell robust on both tasks.
Adding a time-indexed window to our recipe, window-10 (ours), collapses path completion
($95\%{\to}45\%$ at $V{=}4$), since the sparse reward is then earned by catching
a moving schedule rather than by arriving at a target. A single PACER
waypoint cannot path-follow above a walk, and on timed tracking every window
variant falls to $51$--$63\%$ clean versus $96\%$. Given our library and training budget, the velocity
command still completes only $52\%$ of courses at $V{=}5$, at $4$--$8\times$
SoLO's cross-track error, and is $15\%$ clean.

\begin{table}[h]\centering\small
\setlength{\tabcolsep}{4pt}
\begin{tabular}{l ccccc c}
\toprule
 & \multicolumn{5}{c}{path following (\% @ $V$)} & traj\\
\cmidrule(lr){2-6}\cmidrule(l){7-7}
interface (recipe) & $2$ & $3$ & $4$ & $5$ & $5.5$ & clean\%\\
\midrule
SoLO (ours)           & $97$ & \textbf{98} & \textbf{95} & \textbf{71} & \textbf{55} & \textbf{96}\\
window-10 (ours)      & $62$ & $65$ & $45$ & $20$ & $10$ & $51$\\
window-10 (PACER)     & $94$ & $96$ & $80$ & $46$ & $29$ & $60$\\
window-1 (PACER)      & $52$ & $2$  & $0$  & $0$  & $0$  & $63$\\
velocity cmd (PULSE)  & \textbf{98} & $74$ & $64$ & $52$ & $54$ & $15$\\
\bottomrule
\end{tabular}
\caption{\textbf{Interface ablation.} Left: \% of $50$ courses completed at
each matched speed. Right: \% of the $1{,}300$ basketball trajectories
reproduced cleanly within the $1.0$\,m corridor under MPPI. }
\label{tab:ifdensity}
\end{table}

\begin{table}[t]\centering\small
\setlength{\tabcolsep}{3pt}
\begin{tabular}{@{}l ccccc @{\hspace{6pt}}c@{}}
\toprule
 & \multicolumn{5}{c}{path following (\% @ $V$)} & traj\\
\cmidrule(lr){2-6}\cmidrule(l){7-7}
recipe & $2$ & $3$ & $4$ & $5$ & $5.5$ & clean\%\\
\midrule
deployed (full recipe)   & $\textbf{97}$ & $\textbf{98}$ & $\textbf{95}$ & $\textbf{71}$ & $55$ & $96$\\
+ gaussian reward  & $96$ & $98$ & $84$ & $48$ & $36$ & $98$\\
$-$ speed balancing      & $97$ & $96$ & $84$ & $67$ & $49$ & $98$\\
$-$ graded threshold     & $87$ & $85$ & $77$ & $66$ & $\textbf{57}$ & $98$\\
$-$ library (T-pose)     & $64$ & $38$ & $18$ & $4$  & $4$  & $59$\\
\bottomrule
\end{tabular}
\caption{\textbf{Recipe ablations.} The deployed single-goal interface is held
fixed while individual components are added or removed. Left: \% of $50$ courses completed at
each matched speed. Right: \% of the $1{,}300$ basketball trajectories
reproduced cleanly within the $1.0$\,m corridor under MPPI.}
\label{tab:recipeabl}
\end{table}

\paragraph{Recipe ablations.} Holding the deployed single-goal interface fixed
and changing one ingredient at a time (Table~\ref{tab:recipeabl}), each earns
its place. The dense
Gaussian replacement holds low speeds but collapses path-following completion
to $48/36\%$ at $V{=}5/5.5$ (from $71/55\%$). \emph{Speed-balanced sampling} improves high-speed robustness (uniform sampling drops to
$84/67/49\%$ at $V{=}4/5/5.5$ versus the deployed $95/71/55\%$). The
\emph{distance-graded arrival threshold} keeps the humanoid upright. The \emph{initialization
library} is essential and the only ingredient that also governs trajectory
tracking: T-pose initialization collapses path completion ($64\%$ at $V{=}2$ to
$4\%$ at $V{=}5$, with falls on up to $88\%$ of runs) and clean reproduction
($96{\to}59\%$), whereas the other ingredients leave trajectory tracking
untouched because the MPPI backs off to hold the corridor.

\section{Conclusion}
We introduced SoLO, a deliberately under-specified interface for latent
humanoid control: the entire command is a single lookahead goal, and a
sparse-reward training recipe over a library of in-motion states supplies the
robustness the command leaves unspecified. One frozen controller then composes
with classical planners and tracks commanded speeds through one calibrated
knob, without retraining. SoLO halves the path-following error of a retrained
dense-window baseline at a higher completion rate, and cleanly completes
$96\%$ of real basketball trajectories ($54\%$ without any retry) where the
temporal window slows and slides and the explicit speed command undershoots;
ablations show that
over-specifying either the goal or the reward is what breaks tracking at
speed. For latent-skill trajectory control, less specification is better: an
under-specified interface lets physically viable motion emerge from the prior
rather than forcing the policy onto futures it never saw. Extending
the interface to grasping skills, and physical humanoids,
where a one-point command suits real-time planning, is a natural next step.

\paragraph{Limitations.} Our evaluation is limited to simulation with the SMPL
humanoid and a frozen PULSE prior. A new prior or body requires retraining the
mid-level policy and re-running the speed calibration ($7$ rollouts, minutes),
and transfer to physical hardware is untested.

\ifarxiv\clearpage\fi  
{
    \small
    \bibliography{main}
}

\ifarxiv
\twocolumn[\begin{center}{\LARGE\bf Supplementary Material}\end{center}\vspace{1.5em}]
\appendix
\renewcommand{\thefigure}{S\arabic{figure}}
\renewcommand{\thetable}{S\arabic{table}}
\setcounter{figure}{0}\setcounter{table}{0}
\renewcommand{\dbltopfraction}{0.9}
\renewcommand{\dblfloatpagefraction}{0.85}

\raggedbottom  

\section{50-Course Path-Following Results}
\label{app:gallery}
Every course of the path-following bench, run at a matched commanded speed
$V{=}3$\,m/s with all three interfaces overlaid on the reference (SoLO red, PACER
blue, PULSE green): the $25$ analytic-geometry courses
(Figures~\ref{fig:gallery-geom1}--\ref{fig:gallery-geom2}, with the wide
sine-chirp course shown separately in Figure~\ref{fig:sinechirp}) and the $25$
procedural bezier courses (Figures~\ref{fig:gallery-bez1}--\ref{fig:gallery-bez4}).
SoLO tracks tightly across the board; PACER cuts corners on the high-curvature
courses; PULSE drifts off the tight geometries.

\begin{figure}[h]\centering
\includegraphics[width=1\linewidth]{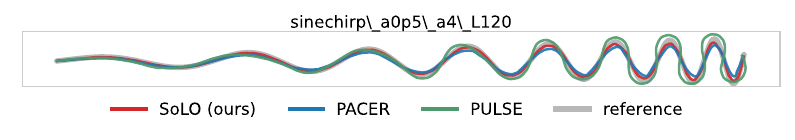}
\caption{\textbf{The sine-chirp course} ($120$\,m) at $V{=}3$\,m/s, shown
separately as it is much wider than the other geometries.}
\label{fig:sinechirp}
\end{figure}


\section{Compute and implementation details}
\label{app:compute}

\paragraph{Hardware and software.} All training and evaluation run on a
\emph{single} NVIDIA RTX~6000 Ada Generation GPU ($48$\,GB), with the physics
simulation, policy, and frozen prior co-resident on that one device. The stack
is IsaacGym~preview-4 (PhysX, GPU pipeline) with the SMPL humanoid ($24$ bodies,
$69$ DoF) and PyTorch~\cite{pulse}; the RL algorithm is PPO~\cite{ppo}. Evaluation is
headless and deterministic (seed $42$).

\paragraph{Training.} Each mid-level policy is trained with PPO across $1024$
parallel environments for $1500$ epochs. On the single GPU this runs at
$\sim$$1.7\times10^{4}$ environment steps/s ($\sim$$3.9$\,s per epoch,
$\sim$$9.8\times10^{7}$ environment frames total), for a wall-clock training
time of $\approx$$1.6$\,hours per model. Every ablation and baseline shares this
budget (env count, epochs, episode length), so cost is identical across arms.
Peak GPU memory during training is $\approx$$14$\,GB --- well under the card's
$48$\,GB --- so training is not memory-bound and several models can be trained
concurrently on one card.

\paragraph{Termination and PPO settings.} A SoLO training episode ends on
arrival within the distance-graded radius of Section~3.2, on a fall
(PULSE's standard rule), after $80$ steps, or when the distance to the target
exceeds its best value so far in the episode (tolerance $0$, after a $10$-step
grace period). The last rule only speeds up training by cutting episodes that
have turned away from the target; it is applied to every SoLO-recipe arm,
including the Gaussian-reward ablation, which differs only in the reward. PPO
follows PULSE's released configuration (discount $\gamma{=}0.99$, GAE
$\lambda{=}0.95$, learning rate $2{\times}10^{-5}$, clip $0.2$).

\paragraph{Mid-level policy network.} The learned controller is a small
feed-forward MLP (Table~\ref{tab:net}). The actor maps the $365$-D observation
(proprioceptive self-state $+$ the $4$-D single lookahead goal) through hidden
layers $2048\!\to\!1024\!\to\!512$ (SiLU) to a $32$-D output: a residual in the
frozen prior's latent space, added to the prior mean $\mu(\text{self-obs})$ and
decoded by the frozen PULSE VAE ~\cite{pulse} into PD targets. The action distribution is a
fixed-$\sigma$ diagonal Gaussian (state-independent, not learned). A separate
critic with the same trunk is used only during training. The learned controller
is thus $\approx$$3.4$\,M parameters; the low-level decoder ($\approx$$9.7$\,M
parameters) is frozen and shared, never updated.

\begin{table}[h]\centering\small
\setlength{\tabcolsep}{4pt}
\begin{tabular}{lcccc}
\toprule
network & in & hidden (SiLU) & out & params \\
\midrule
actor (deployed)   & $365$ & $2048,1024,512$ & $32$ & $3.39$\,M \\
critic (train)     & $365$ & $2048,1024,512$ & $1$  & $3.37$\,M \\
decoder (frozen)   & $390$ & $3096,2048,1024$ & $69$ & $9.72$\,M \\
\bottomrule
\end{tabular}
\caption{Network sizes (all MLPs). Only the actor is used at deployment; the
critic is training-only, and the PULSE decoder is frozen and shared across all
arms. Decoder input $390 =$ proprioception $+$ the $32$-D latent; output is the
$69$-D PD joint target.}
\label{tab:net}
\end{table}

\paragraph{Inference latency.} At deployment a control step is one actor forward
pass followed by one frozen-decoder forward pass. On the RTX~6000 Ada, at the
single-agent batch used for rollouts, the actor takes $\approx$$0.08$\,ms and the
decoder $\approx$$0.09$\,ms, for $\approx$$0.17$\,ms per control step; the MPPI /
pure-pursuit~\cite{williams2017mppi, coulter1992pure} high level adds a small CPU cost. The control loop runs at
$30$\,Hz ($33.3$\,ms budget), so network inference uses under $1\%$ of the
per-step budget --- the interface is comfortably real-time with large headroom
(batched to $1024$ agents the two forward passes total $\approx$$1.3$\,ms).

\section{Bezier course generation}
\label{app:bezier}
The $25$ bezier courses are procedurally generated as arc-length-parameterized
random-walk polylines with block-heterogeneous curvature, so each course mixes
sweeping arcs with sharp kinks. For a given seed:
\begin{itemize}\setlength{\itemsep}{.15em}
\item \textbf{Size.} Total arc length $\sim\mathcal{U}(100, 250)$\,m and segment
length $\sim\mathcal{U}(1.0, 1.5)$\,m; the number of heading segments is
$n=\mathrm{round}(\text{length}/\text{seg})$.
\item \textbf{Curvature blocks.} The $n$ segments are split into $4$--$8$
contiguous blocks; each block is randomly assigned a regime. A \emph{tight}
block draws a per-segment heading change $\sim\mathcal{U}(\pm 75^\circ, \pm
90^\circ)$ with a short smoothing window ($2$--$3$), producing small-radius
kinks. A \emph{sweeping} block uses a \emph{signed} curvature bias
$\sim\mathcal{U}(10, 25)^\circ$ per segment (a consistent turn direction) plus
$\pm 10^\circ$ noise with a longer smoothing window ($4$--$6$), producing genuine
arcs of $\sim$$3$--$7$\,m radius rather than near-straight drift. Blocks are
assigned so the tight-arc fraction lands in $[0.35, 0.65]$, with at least one
block of each type.
\item \textbf{Tracing.} The per-segment heading deltas are moving-average
smoothed, integrated to absolute heading (start facing $+x$), and traced as a
dense polyline ($100$ samples/segment); the low-level path is then the
arc-length polyline itself.
\item \textbf{Self-intersection screen.} Each candidate is tested for
self-crossing with an exact segment--segment intersection check on the
resampled polyline (non-adjacent segment pairs); self-intersecting courses are
rejected. Seeds are scanned upward until $25$ non-self-intersecting courses are
accepted, giving a deterministic, reproducible set.
\end{itemize}
The analytic-geometry courses (circles, ellipses, polygons, reentrant stars,
sinusoidal rings, staircases, figure-eights, rose curves) are closed-form and
listed by name in Figures~\ref{fig:gallery-geom1}--\ref{fig:gallery-geom2}.

\section{Omnidirectional single-goal reaching}
\label{app:fanout}
To visualize that the single-goal interface reaches targets in \emph{all}
directions from one canonical start, Figure~\ref{fig:fanout} sweeps the goal
angle over the full circle ($-\pi$ to $\pi$) and the goal distance from $1$ to
$12$\,m, from an in-motion start facing $+x$. Each trace is a single reaching
rollout coloured by realized speed; only a static point goal is ever commanded,
so both the curvature (turn-in-place to reach behind) and the speed (acceleration
toward far targets) are emergent.

\begin{figure}[h]\centering
\includegraphics[width=0.92\linewidth]{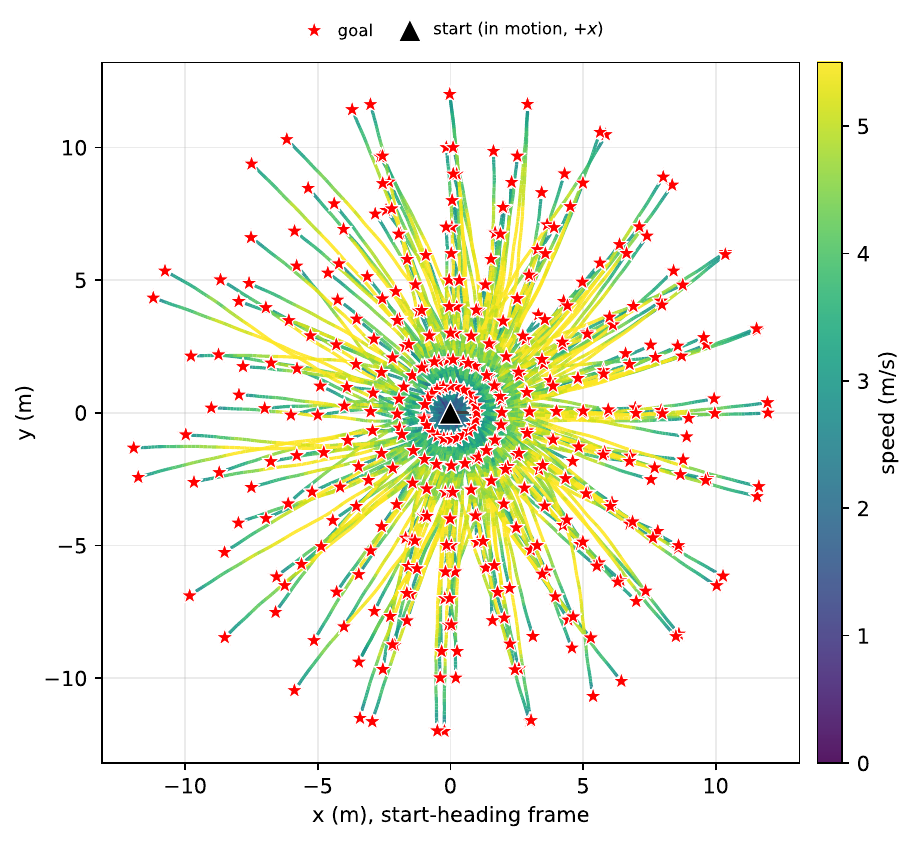}
\caption{\textbf{Omnidirectional reach fan.} From one start facing $+x$
(triangle), SoLO reaches point goals across the full $-\pi$ to $\pi$ range and
$1$--$12$\,m distances; paths are coloured by emergent speed. Reaching directly
behind requires a turn-around from a near-stationary start; forward and side
targets are reached in motion.}
\label{fig:fanout}
\end{figure}

\section{Basketball trajectory selection}
\label{app:bball}
The timed trajectory-tracking benchmark uses $1{,}300$ real basketball player
root trajectories derived from the Sports-Traj dataset (broadcast-video
court tracking, $25$\,fps) \cite{xu2025sportstraj}. We select and clean them as follows.

\paragraph{Cleaning.} Raw court-tracking clips, stitched at clip seams, contain
non-physical position spikes and teleports. For each trajectory we iteratively
\emph{despike}: a frame whose implied step speed exceeds a human sprint ceiling
of $9$\,m/s is marked non-physical and replaced by linear interpolation from its
physical neighbours (endpoints kept), repeated until no step violates the cap; we
then lightly Gaussian-smooth the $(x,y)$ track ($\sigma{=}1$ frame) and recompute
arc length, duration, and mean speed. A trajectory that still has more than
$3\%$ of steps above $1.3\times$ the cap after despiking (irreparable glitches),
or that is degenerate after cleaning (arc length $<2$\,m or mean speed
$<0.4$\,m/s), is dropped.

\paragraph{Speed balancing.} The raw pool of player trajectories is far from
uniform in speed. From the cleaned pool we therefore sample \emph{exactly} $100$
trajectories per $0.5$\,m/s mean-speed bin over $[0.5, 7.0]$\,m/s --- $13$ bins
$\times$ $100 = 1{,}300$ trajectories --- so every speed regime is represented
equally and aggregate metrics are not dominated by the over-represented
mid-range clips. The resulting set spans $0.6$--$7.0$\,m/s mean speed.

\paragraph{Resampling.} Each cleaned trajectory is resampled to one reference
vertex per control step ($30$\,Hz), so the timed-tracking schedule
(``be at reference vertex $j$ at time $j/30$\,s'') is defined directly on the
vertices. The selection and cleaning are deterministic; we will release the full
processed set of $1{,}300$ trajectories together with our code.

\twocolumn[
{\centering\scriptsize
\setlength{\tabcolsep}{2.4pt}
\begin{tabular}{l ccc@{\hspace{7pt}}ccc@{\hspace{7pt}}ccc@{\hspace{7pt}}ccc@{\hspace{7pt}}c}
\toprule
 & \multicolumn{3}{c@{\hspace{7pt}}}{first attempt clean (\%)} & \multicolumn{3}{c@{\hspace{7pt}}}{final clean (\%)} & \multicolumn{3}{c@{\hspace{7pt}}}{$|\Delta t|$ (s)} & \multicolumn{3}{c@{\hspace{7pt}}}{distance error (m)} & \\
bin (m/s) & SoLO & PACER & PULSE & SoLO & PACER & PULSE & SoLO & PACER & PULSE & SoLO & PACER & PULSE & $n$\\
\midrule
$0.5$--$1.0$ & \bst{$92.7${\tiny$\pm$9.2}} & $91.7${\tiny$\pm$4.9} & $30.3${\tiny$\pm$2.1} & \bst{$93.7${\tiny$\pm$7.5}} & \bst{$93.7${\tiny$\pm$6.7}} & $41.0${\tiny$\pm$8.9} & $1.18$ & $1.17$ & \bst{$1.16$} & \bst{$0.34$} & $0.37$ & $0.52$ & $41$\\
$1.0$--$1.5$ & \bst{$95.7${\tiny$\pm$4.0}} & $85.3${\tiny$\pm$1.5} & $22.0${\tiny$\pm$1.0} & \bst{$96.7${\tiny$\pm$4.0}} & $96.3${\tiny$\pm$3.1} & $46.3${\tiny$\pm$10.3} & $0.95$ & \bst{$0.93$} & \bst{$0.93$} & \bst{$0.54$} & $0.60$ & $0.76$ & $46$\\
$1.5$--$2.0$ & \bst{$89.7${\tiny$\pm$3.2}} & $45.3${\tiny$\pm$2.1} & $11.7${\tiny$\pm$4.5} & \bst{$97.0${\tiny$\pm$3.5}} & $90.3${\tiny$\pm$3.8} & $40.7${\tiny$\pm$10.7} & \bst{$0.77$} & $0.78$ & $0.79$ & \bst{$0.74$} & $0.86$ & $1.08$ & $39$\\
$2.0$--$2.5$ & \bst{$86.0${\tiny$\pm$3.5}} & $39.3${\tiny$\pm$3.1} & $12.0${\tiny$\pm$3.5} & \bst{$98.3${\tiny$\pm$1.5}} & $89.3${\tiny$\pm$3.1} & $29.7${\tiny$\pm$3.2} & \bst{$0.52$} & $0.54$ & $0.58$ & \bst{$0.99$} & $1.11$ & $1.39$ & $29$\\
$2.5$--$3.0$ & \bst{$80.3${\tiny$\pm$2.5}} & $23.0${\tiny$\pm$2.6} & $5.3${\tiny$\pm$1.2} & \bst{$98.0${\tiny$\pm$1.0}} & $79.3${\tiny$\pm$2.5} & $21.0${\tiny$\pm$4.4} & \bst{$0.43$} & $0.60$ & $0.88$ & \bst{$1.16$} & $1.35$ & $1.76$ & $19$\\
$3.0$--$3.5$ & \bst{$65.7${\tiny$\pm$11.5}} & $14.0${\tiny$\pm$1.0} & $3.3${\tiny$\pm$1.5} & \bst{$95.0${\tiny$\pm$2.0}} & $70.7${\tiny$\pm$4.6} & $12.0${\tiny$\pm$2.6} & \bst{$0.41$} & $0.49$ & $0.90$ & \bst{$1.32$} & $1.50$ & $1.97$ & $11$\\
$3.5$--$4.0$ & \bst{$53.3${\tiny$\pm$12.5}} & $6.3${\tiny$\pm$0.6} & $2.3${\tiny$\pm$0.6} & \bst{$96.0${\tiny$\pm$1.7}} & $57.0${\tiny$\pm$5.3} & $12.3${\tiny$\pm$0.6} & \bst{$0.40$} & $0.44$ & $1.03$ & $1.75$ & \bst{$1.71$} & $2.49$ & $10$\\
$4.0$--$4.5$ & \bst{$40.3${\tiny$\pm$7.2}} & $5.0${\tiny$\pm$1.0} & $0.3${\tiny$\pm$0.6} & \bst{$95.7${\tiny$\pm$0.6}} & $46.7${\tiny$\pm$5.1} & $7.3${\tiny$\pm$2.5} & \bst{$0.65$} & $0.77$ & $1.76$ & \bst{$2.78$} & $2.82$ & $3.76$ & $7$\\
$4.5$--$5.0$ & \bst{$31.3${\tiny$\pm$10.7}} & $4.0${\tiny$\pm$1.0} & $0.3${\tiny$\pm$0.6} & \bst{$95.7${\tiny$\pm$1.5}} & $39.0${\tiny$\pm$2.6} & $7.7${\tiny$\pm$2.3} & \bst{$0.93$} & $1.16$ & $2.34$ & $3.47$ & \bst{$3.42$} & $4.51$ & $6$\\
$5.0$--$5.5$ & \bst{$23.0${\tiny$\pm$2.6}} & $3.0${\tiny$\pm$1.0} & $0.3${\tiny$\pm$0.6} & \bst{$96.3${\tiny$\pm$2.1}} & $35.0${\tiny$\pm$2.0} & $5.0${\tiny$\pm$1.7} & \bst{$0.91$} & $1.00$ & $2.59$ & \bst{$3.60$} & $3.73$ & $4.69$ & $5$\\
\midrule
$5.5$--$6.0$$^\dagger$ & \bst{$19.7${\tiny$\pm$6.1}} & $3.3${\tiny$\pm$1.5} & $0.0${\tiny$\pm$0.0} & \bst{$95.7${\tiny$\pm$0.6}} & $27.7${\tiny$\pm$1.5} & $10.3${\tiny$\pm$2.1} & \bst{$0.92$} & $1.03$ & $2.07$ & $4.18$ & \bst{$4.16$} & $5.25$ & $9$\\
$6.0$--$6.5$$^\dagger$ & \bst{$15.0${\tiny$\pm$5.3}} & $1.7${\tiny$\pm$0.6} & $0.0${\tiny$\pm$0.0} & \bst{$94.7${\tiny$\pm$2.1}} & $27.7${\tiny$\pm$1.5} & $10.7${\tiny$\pm$0.6} & \bst{$1.30$} & $1.31$ & $2.53$ & \bst{$4.38$} & $4.49$ & $5.17$ & $8$\\
$6.5$--$7.0$$^\dagger$ & \bst{$5.3${\tiny$\pm$1.2}} & $1.0${\tiny$\pm$0.0} & $0.3${\tiny$\pm$0.6} & \bst{$96.3${\tiny$\pm$2.1}} & $27.3${\tiny$\pm$2.1} & $7.3${\tiny$\pm$2.5} & \bst{$1.59$} & $1.79$ & $3.47$ & \bst{$6.29$} & $6.31$ & $7.20$ & $6$\\
\midrule
$0.5$--$5.5$ (in range) & \bst{$65.8${\tiny$\pm$4.4}} & $31.7${\tiny$\pm$1.3} & $8.8${\tiny$\pm$1.3} & \bst{$96.2${\tiny$\pm$2.1}} & $69.7${\tiny$\pm$2.2} & $22.3${\tiny$\pm$4.1} & \bst{$0.79$} & $0.82$ & $1.01$ & \bst{$0.98$} & $1.06$ & $1.38$ & $212$\\
$5.5$--$7.0$$^\dagger$ & \bst{$13.3${\tiny$\pm$4.0}} & $2.0${\tiny$\pm$0.7} & $0.1${\tiny$\pm$0.2} & \bst{$95.6${\tiny$\pm$0.2}} & $27.6${\tiny$\pm$1.2} & $9.4${\tiny$\pm$0.7} & \bst{$1.24$} & $1.33$ & $2.59$ & \bst{$4.76$} & $4.80$ & $5.67$ & $23$\\
all $1{,}300$ & \bst{$53.7${\tiny$\pm$3.9}} & $24.8${\tiny$\pm$1.0} & $6.8${\tiny$\pm$1.0} & \bst{$96.1${\tiny$\pm$1.6}} & $60.0${\tiny$\pm$1.7} & $19.3${\tiny$\pm$3.2} & \bst{$0.84$} & $0.88$ & $1.17$ & \bst{$1.36$} & $1.44$ & $1.82$ & $235$\\
\bottomrule
\end{tabular}
\captionof{table}{Timed trajectory tracking per $0.5$\,m/s speed bin, $3$ evaluation
seeds. Clean rates: mean$\,\pm\,$std over seeds. $|\Delta t|$ (arrival-time error)
and distance error: on the common clean set, mean over seeds; $n$: size of the
common clean set, i.e.\ the number of trajectories in that row that all three
methods reproduce cleanly (mean over seeds). All averages are taken over
trajectories, not over bins. Shaded: best of the three methods.
Clean rate, timing and distance trade off: a controller can stay inside the
corridor by slowing down, as the backoff does, at the cost of arriving late and
falling behind the scheduled position. The distance error therefore grows with
speed for every method, and the errors are compared only on the common set,
which is dominated by slow trajectories.}
\label{tab:perbin}\par}
\vspace{1.2em}
{\centering\scriptsize
\setlength{\tabcolsep}{3.5pt}
\begin{tabular}{ll ccc@{\hspace{12pt}}ccc}
\toprule
 & & \multicolumn{3}{c@{\hspace{12pt}}}{first attempt (\%)} & \multicolumn{3}{c}{final (\%)}\\
range (m/s) & corridor (m) & SoLO (ours) & PACER & PULSE & SoLO (ours) & PACER & PULSE\\
\midrule
$0.5$--$5.5$ (in range) & $1.0$ & $\mathbf{65.8}${\tiny$\pm$4.4} & $31.7${\tiny$\pm$1.3} & $8.8${\tiny$\pm$1.3} & $\mathbf{96.2}${\tiny$\pm$2.1} & $69.7${\tiny$\pm$2.2} & $22.3${\tiny$\pm$4.1}\\
 & $0.75$ & $\mathbf{42.5}${\tiny$\pm$3.6} & $20.1${\tiny$\pm$1.9} & $6.0${\tiny$\pm$0.9} & $\mathbf{50.0}${\tiny$\pm$3.7} & $25.1${\tiny$\pm$2.5} & $7.7${\tiny$\pm$1.5}\\
\midrule
$5.5$--$7.0$$^\dagger$ & $1.0$ & $\mathbf{13.3}${\tiny$\pm$4.0} & $2.0${\tiny$\pm$0.7} & $0.1${\tiny$\pm$0.2} & $\mathbf{95.6}${\tiny$\pm$0.2} & $27.6${\tiny$\pm$1.2} & $9.4${\tiny$\pm$0.7}\\
 & $0.75$ & $\mathbf{4.1}${\tiny$\pm$1.7} & $0.6${\tiny$\pm$0.5} & $0.0${\tiny$\pm$0.0} & $\mathbf{23.6}${\tiny$\pm$2.1} & $3.3${\tiny$\pm$0.7} & $2.0${\tiny$\pm$0.3}\\
\midrule
all $1{,}300$ & $1.0$ & $\mathbf{53.7}${\tiny$\pm$3.9} & $24.8${\tiny$\pm$1.0} & $6.8${\tiny$\pm$1.0} & $\mathbf{96.1}${\tiny$\pm$1.6} & $60.0${\tiny$\pm$1.7} & $19.3${\tiny$\pm$3.2}\\
 & $0.75$ & $\mathbf{33.6}${\tiny$\pm$2.5} & $15.6${\tiny$\pm$1.4} & $4.6${\tiny$\pm$0.7} & $\mathbf{43.9}${\tiny$\pm$2.7} & $20.1${\tiny$\pm$1.9} & $6.4${\tiny$\pm$1.1}\\

\bottomrule
\end{tabular}
\captionof{table}{Clean rate at the $1$\,m and a $0.75$\,m corridor, same recordings as
Table~2 rescored, $3$ evaluation seeds
(mean$\,\pm\,$std). First attempt: clean at that corridor on the first attempt;
final: after backoff.}
\label{tab:corridor}\par}
\vspace{1.5em}
]
\section{Timed trajectory tracking: detailed results}
\label{app:tracking}
All numbers in this section come from the evaluation of
Table~2: $1{,}300$ basketball trajectories, three evaluation
seeds ($42$, $43$, $44$), every attempt recorded, mean$\,\pm\,$std over seeds
unless stated otherwise. Clean means within the $1$\,m corridor at every vertex
with no fall. A trajectory without a recording counts as a failure (one
trajectory in seed $43$, for every method). $^\dagger$Beyond every method's
training range.

\subsection{Per-speed-bin results}
Table~\ref{tab:perbin} breaks Table~2 down by $0.5$\,m/s
mean-speed bin ($100$ trajectories each). Arrival-time error $|\Delta t|$ and
time-indexed distance error are compared on the trajectories that all three
methods reproduce cleanly (the common set; $n$ is its size, mean over seeds).
Every average is over trajectories: a range row pools all trajectories of that
range, so it is not the mean of its bin rows. The common set shrinks quickly
with speed because the baselines rarely stay clean at speed, so these errors
describe mostly slow trajectories.

\subsection{A tighter corridor}
\label{app:corridor}
The backoff targets the $1$\,m corridor of the main text. Rescoring the same
recordings with a $0.75$\,m corridor (Table~\ref{tab:corridor}) lowers every
method's clean rate, but the ranking SoLO $>$ PACER $>$ PULSE holds, both on the
first attempt and after backoff.
\subsection{SoLO over its own clean runs}
Table~\ref{tab:solo-own} reports
SoLO alone, over every trajectory it reproduces cleanly ($1{,}249$ of $1{,}300$ on
average) rather than over the common set. The distance error grows steadily with
speed, as the scheduled position runs ahead faster; the arrival-time error is
lowest at $2.5$--$3.5$\,m/s and rises toward both ends, most on the extrapolation
bins, where clean runs rely on the backoff (Table~2) and so arrive late.

\par\medskip\noindent\begin{minipage}{\linewidth}\centering\scriptsize
\setlength{\tabcolsep}{3pt}
\begin{tabular}{lcccc}
\toprule
bin (m/s) & clean \% & $|\Delta t|$ (s) & dist.\ (m) & $n$\\
\midrule
$0.5$--$1.0$ & $93.7${\tiny$\pm$7.5} & $1.19${\tiny$\pm$0.01} & $0.44${\tiny$\pm$0.03} & $94$\\
$1.0$--$1.5$ & $96.7${\tiny$\pm$4.0} & $0.95${\tiny$\pm$0.02} & $0.59${\tiny$\pm$0.01} & $97$\\
$1.5$--$2.0$ & $97.0${\tiny$\pm$3.5} & $0.78${\tiny$\pm$0.01} & $0.76${\tiny$\pm$0.01} & $97$\\
$2.0$--$2.5$ & $98.3${\tiny$\pm$1.5} & $0.61${\tiny$\pm$0.00} & $0.92${\tiny$\pm$0.01} & $98$\\
$2.5$--$3.0$ & $98.0${\tiny$\pm$1.0} & $0.55${\tiny$\pm$0.01} & $1.06${\tiny$\pm$0.02} & $98$\\
$3.0$--$3.5$ & $95.0${\tiny$\pm$2.0} & $0.52${\tiny$\pm$0.04} & $1.26${\tiny$\pm$0.02} & $95$\\
$3.5$--$4.0$ & $96.0${\tiny$\pm$1.7} & $0.65${\tiny$\pm$0.03} & $1.70${\tiny$\pm$0.02} & $96$\\
$4.0$--$4.5$ & $95.7${\tiny$\pm$0.6} & $0.83${\tiny$\pm$0.01} & $2.09${\tiny$\pm$0.05} & $96$\\
$4.5$--$5.0$ & $95.7${\tiny$\pm$1.5} & $1.18${\tiny$\pm$0.12} & $2.47${\tiny$\pm$0.07} & $96$\\
$5.0$--$5.5$ & $96.3${\tiny$\pm$2.1} & $1.46${\tiny$\pm$0.06} & $2.92${\tiny$\pm$0.06} & $96$\\
\midrule
$5.5$--$6.0$$^\dagger$ & $95.7${\tiny$\pm$0.6} & $1.54${\tiny$\pm$0.14} & $3.08${\tiny$\pm$0.03} & $96$\\
$6.0$--$6.5$$^\dagger$ & $94.7${\tiny$\pm$2.1} & $1.91${\tiny$\pm$0.05} & $3.65${\tiny$\pm$0.07} & $95$\\
$6.5$--$7.0$$^\dagger$ & $96.3${\tiny$\pm$2.1} & $2.23${\tiny$\pm$0.08} & $4.07${\tiny$\pm$0.05} & $96$\\
\midrule
$0.5$--$5.5$ (in range) & $96.2${\tiny$\pm$2.1} & $0.87${\tiny$\pm$0.00} & $1.42${\tiny$\pm$0.01} & $962$\\
$5.5$--$7.0$$^\dagger$ & $95.6${\tiny$\pm$0.2} & $1.89${\tiny$\pm$0.09} & $3.60${\tiny$\pm$0.05} & $287$\\
all $1{,}300$ & $96.1${\tiny$\pm$1.6} & $1.11${\tiny$\pm$0.02} & $1.92${\tiny$\pm$0.01} & $1{,}249$\\
\bottomrule
\end{tabular}
\captionof{table}{SoLO on its own clean runs, $3$ evaluation seeds (mean$\,\pm\,$std).
$|\Delta t|$: arrival-time error; dist.: time-indexed distance error; $n$: number
of trajectories in that row SoLO reproduces cleanly, over which both errors are
averaged (mean over seeds). Averages are over trajectories, not over bins.}
\label{tab:solo-own}
\end{minipage}\par\medskip

\section{Speed calibration and the speed bound}
\label{app:speed}

\paragraph{The shared $5.5$\,m/s bound.} ``Trained up to $5.5$\,m/s'' means the
sampled trajectory speed for PACER and the $(v,\omega)$ command range for PULSE's
low level; SoLO has no speed command. The binding quantity for all three is the
speed the shared frozen prior can sustain on this humanoid, which we measured by
commanding each method at a constant speed on a straight course
(Figure~\ref{fig:speedbound}). Up to $5$\,m/s SoLO and PACER follow the command
closely, while PULSE undershoots from $2$\,m/s on. From $5.5$\,m/s PACER falls at
every command, SoLO saturates at $5.73$\,m/s, and PULSE stays below $4.6$\,m/s.
The ceiling is not set by the training range: PACER trained on $[1.0,4.5]$,
$[0.5,5.5]$ or $[0.5,6.0]$\,m/s realizes at most $5.29$, $5.43$ and $5.49$\,m/s and
falls from $5.5$, $5.5$ and $6.0$\,m/s on (Table~\ref{tab:ceiling}), so widening the
range buys nothing. No method sustains $6$--$7$\,m/s, so the $5.5$--$7.0$\,m/s bins
are extrapolation for every method: real-player sprints that are tracked by bursts
and mostly through the backoff (at most $13\%$ of these trajectories are clean on
the first attempt for any method, Table~2).

\par\medskip\noindent\begin{minipage}{\linewidth}\centering
\includegraphics[width=\linewidth]{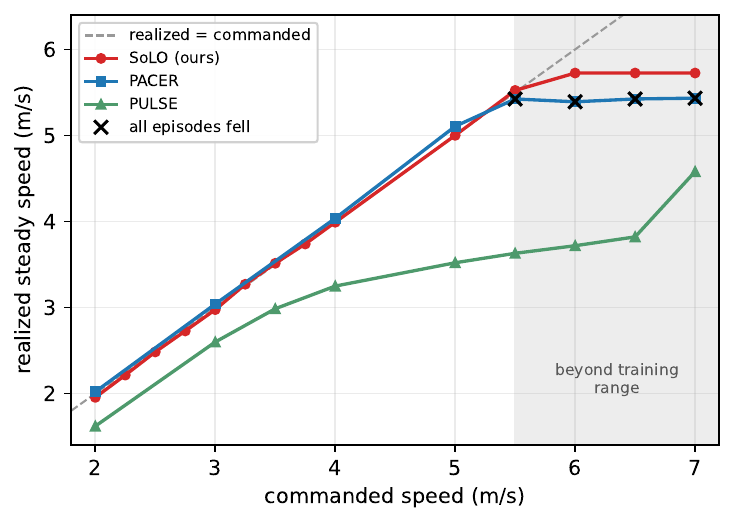}
\captionof{figure}{Commanded vs.\ realized steady speed on a straight course for the methods
of Table~2 (PACER and PULSE trained on $[0.5,5.5]$\,m/s; SoLO commanded through its
calibration). $\times$: both episodes fell. Commands from $4$\,m/s: $1{,}000$\,m
course with early termination disabled; lower commands: shorter sweeps of the same
checkpoints.}
\label{fig:speedbound}
\end{minipage}\par\medskip

\par\medskip\noindent\begin{minipage}{\linewidth}\centering\scriptsize
\setlength{\tabcolsep}{4pt}
\begin{tabular}{c ccc}
\toprule
 & \multicolumn{3}{c}{PACER trained on}\\
cmd.\ (m/s) & $[1.0,4.5]$ & $[0.5,5.5]$ & $[0.5,6.0]$\\
\midrule
$4.0$ & $4.07$ & $4.04$ & $4.04$\\
$5.0$ & $5.07$ & $5.11$ & $5.03$\\
$5.5$ & $5.29^{\times}$ & $5.42^{\times}$ & $5.48$\\
$6.0$ & $5.22^{\times}$ & $5.39^{\times}$ & $5.49^{\times}$\\
$6.5$ & $5.23^{\times}$ & $5.42^{\times}$ & $5.46^{\times}$\\
$7.0$ & $5.18^{\times}$ & $5.43^{\times}$ & $5.33^{\times}$\\
\bottomrule
\end{tabular}
\captionof{table}{Realized steady speed (m/s) of PACER trained on three speed ranges,
$1{,}000$\,m straight course, early termination disabled, mean of $2$ episodes.
$^{\times}$Both episodes fell (root below $0.5$\,m); unmarked cells had no fall.}
\label{tab:ceiling}
\end{minipage}\par\medskip

\begin{figure*}[h]\centering
\includegraphics[width=0.86\linewidth]{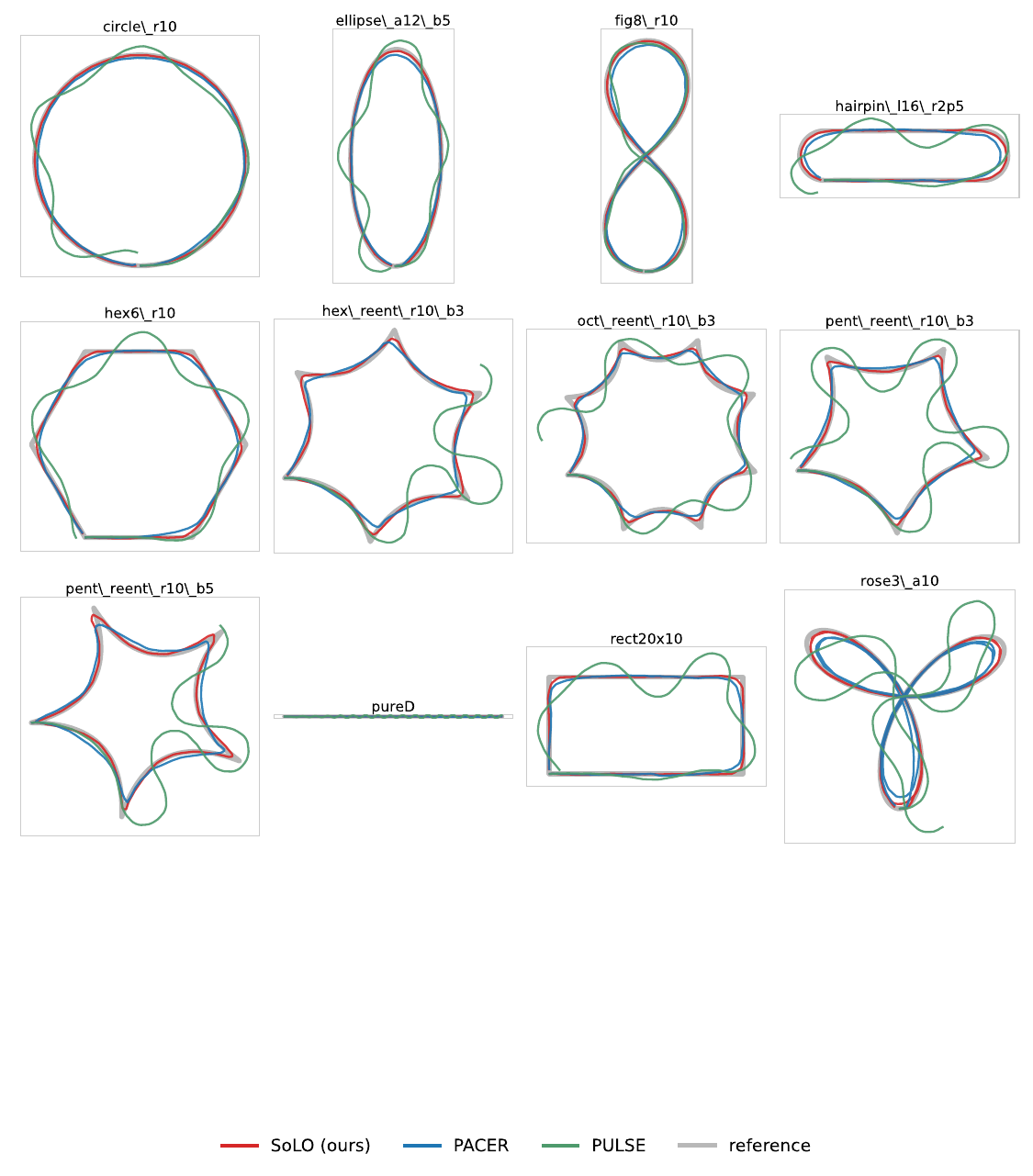}
\caption{\textbf{Analytic-geometry courses (1/2)} at $V{=}3$\,m/s: SoLO (red),
PACER (blue), PULSE (green) on the reference (gray).}
\label{fig:gallery-geom1}
\end{figure*}

\begin{figure*}[h]\centering
\includegraphics[width=0.86\linewidth]{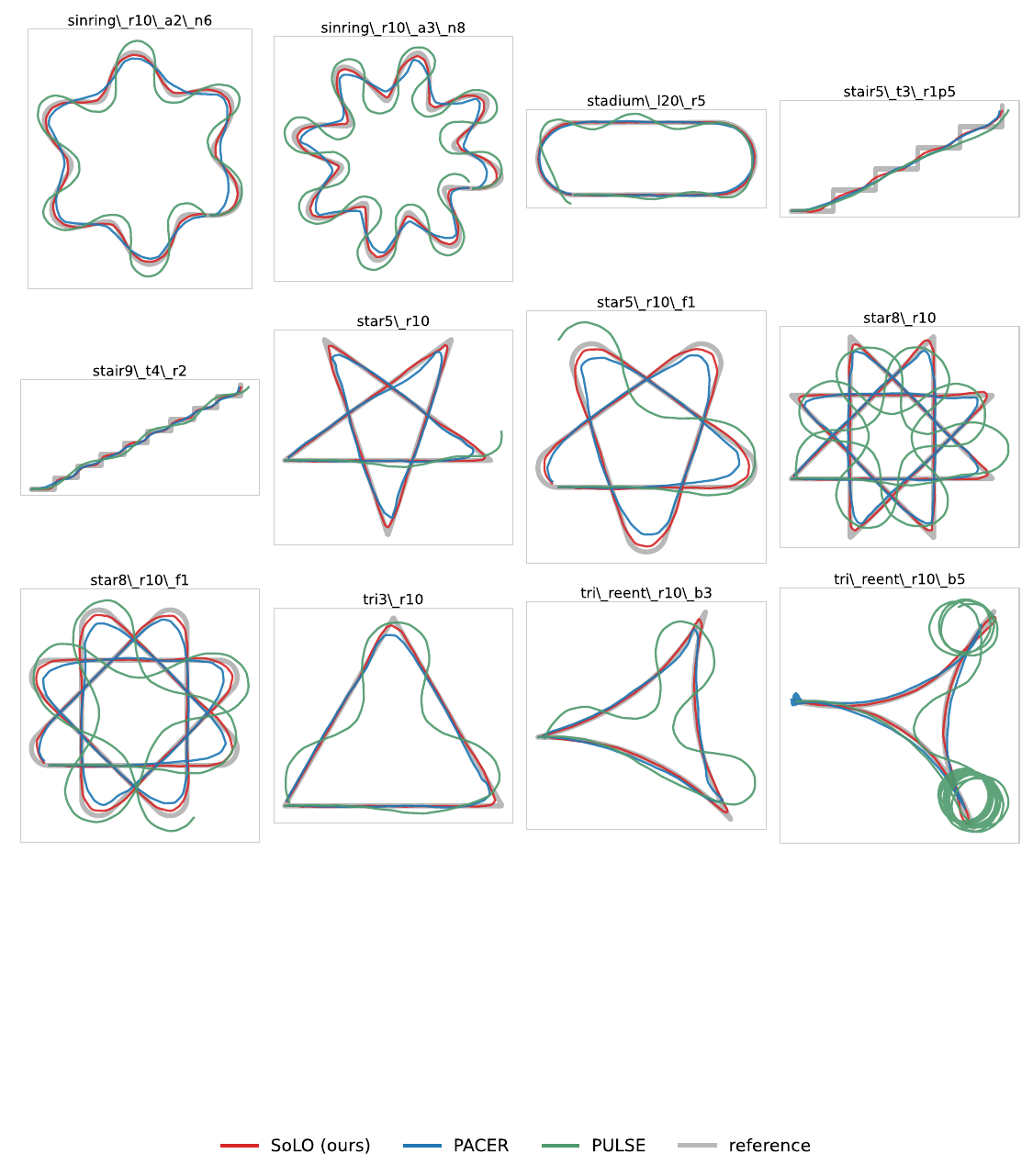}
\caption{\textbf{Analytic-geometry courses (2/2)} at $V{=}3$\,m/s.}
\label{fig:gallery-geom2}
\end{figure*}

\begin{figure*}[h]\centering
\includegraphics[width=0.82\linewidth]{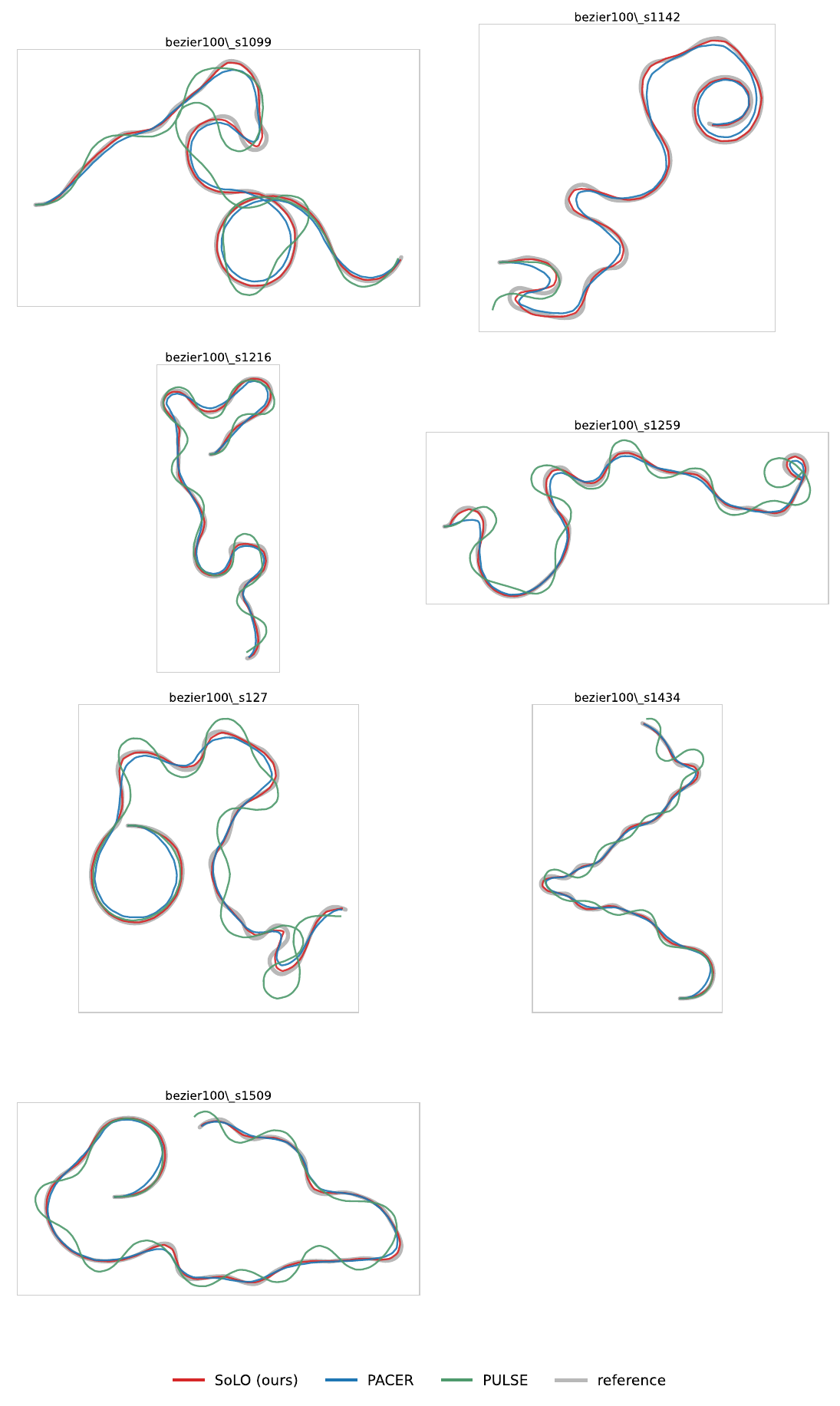}
\caption{\textbf{Procedural bezier courses (1/4)} at $V{=}3$\,m/s: SoLO (red),
PACER (blue), PULSE (green) on the reference (gray).}
\label{fig:gallery-bez1}
\end{figure*}

\begin{figure*}[h]\centering
\includegraphics[width=0.82\linewidth]{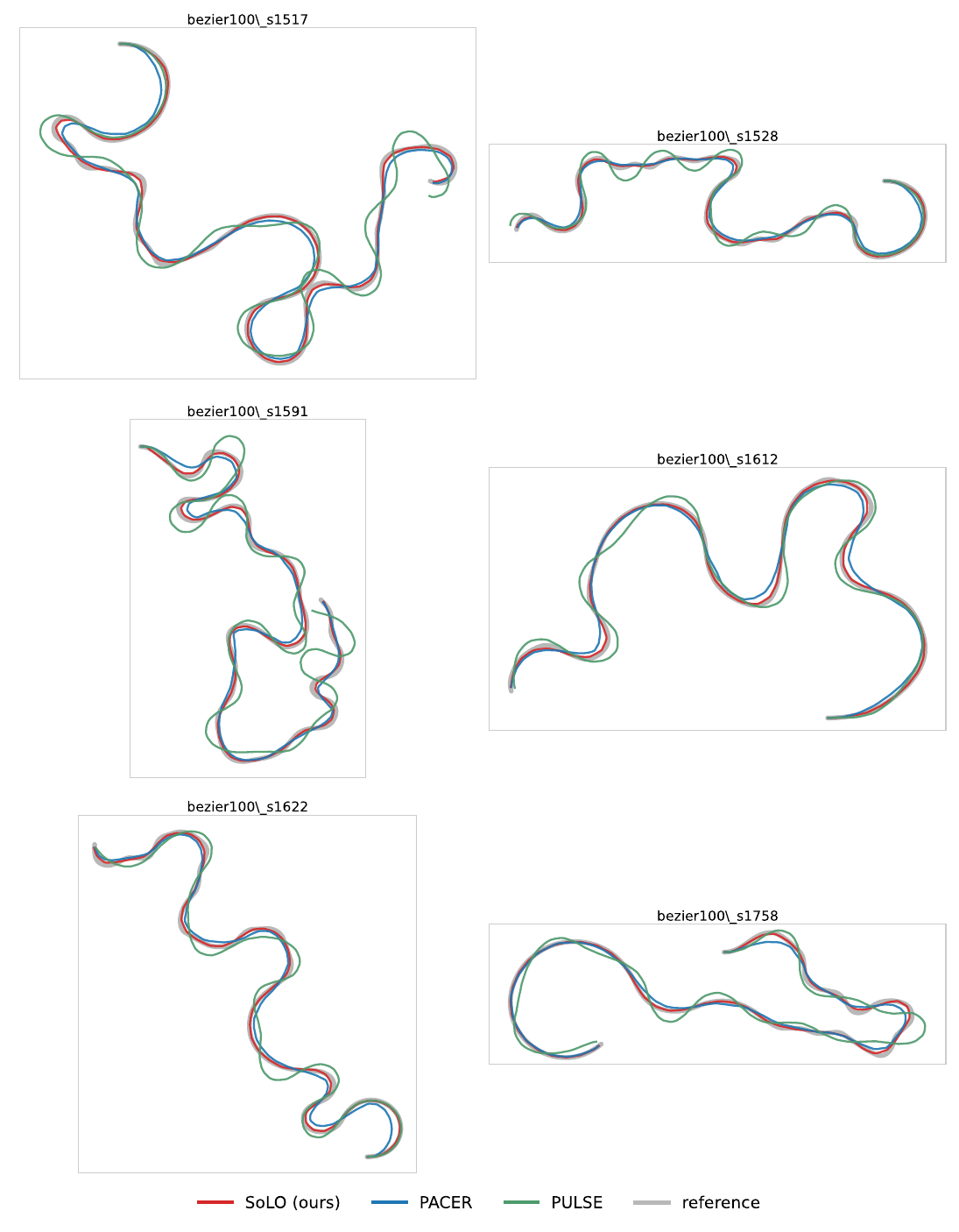}
\caption{\textbf{Procedural bezier courses (2/4)} at $V{=}3$\,m/s.}
\label{fig:gallery-bez2}
\end{figure*}

\begin{figure*}[p]\centering
\includegraphics[width=0.82\linewidth]{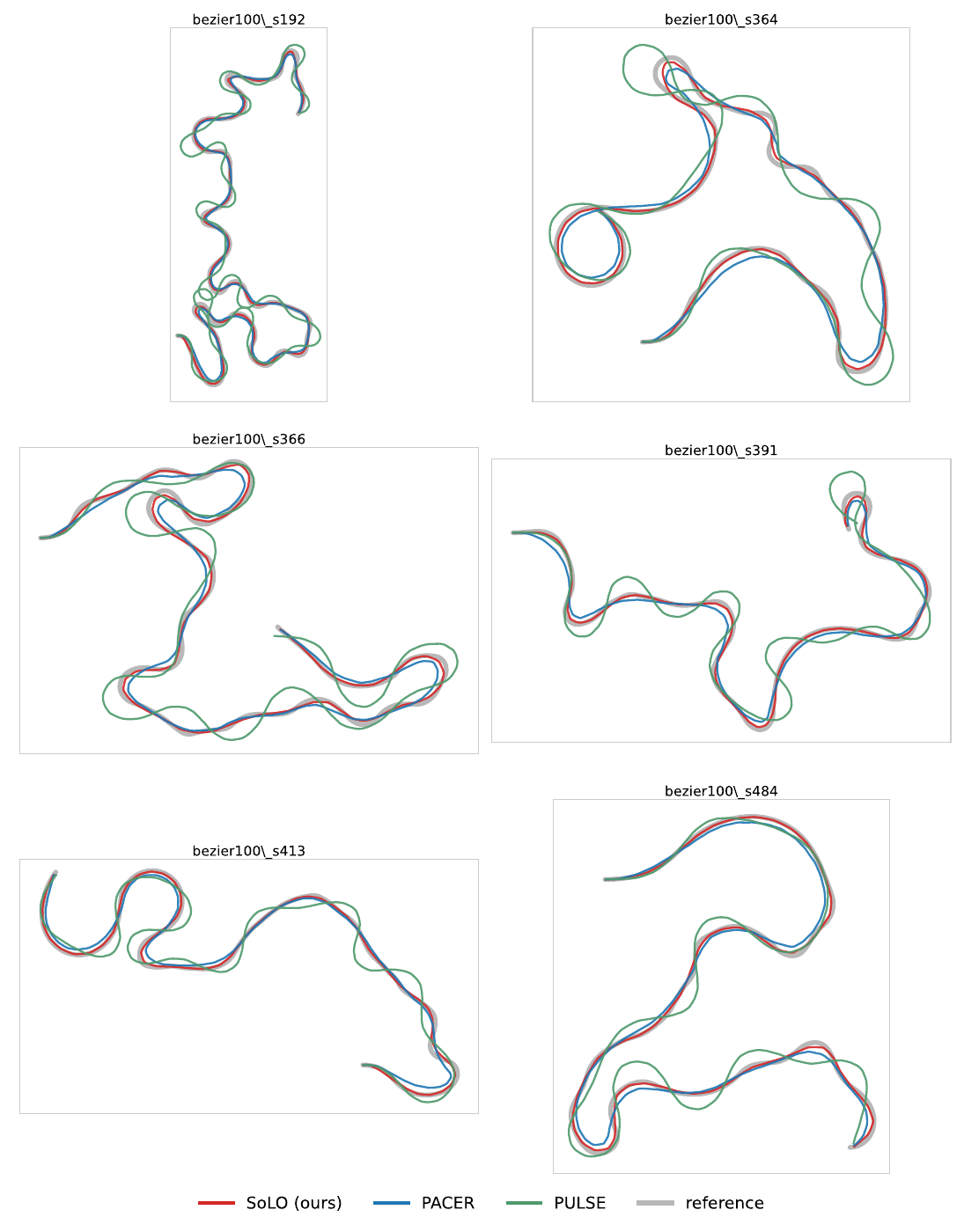}
\caption{\textbf{Procedural bezier courses (3/4)} at $V{=}3$\,m/s.}
\label{fig:gallery-bez3}
\end{figure*}

\begin{figure*}[p]\centering
\includegraphics[width=0.82\linewidth]{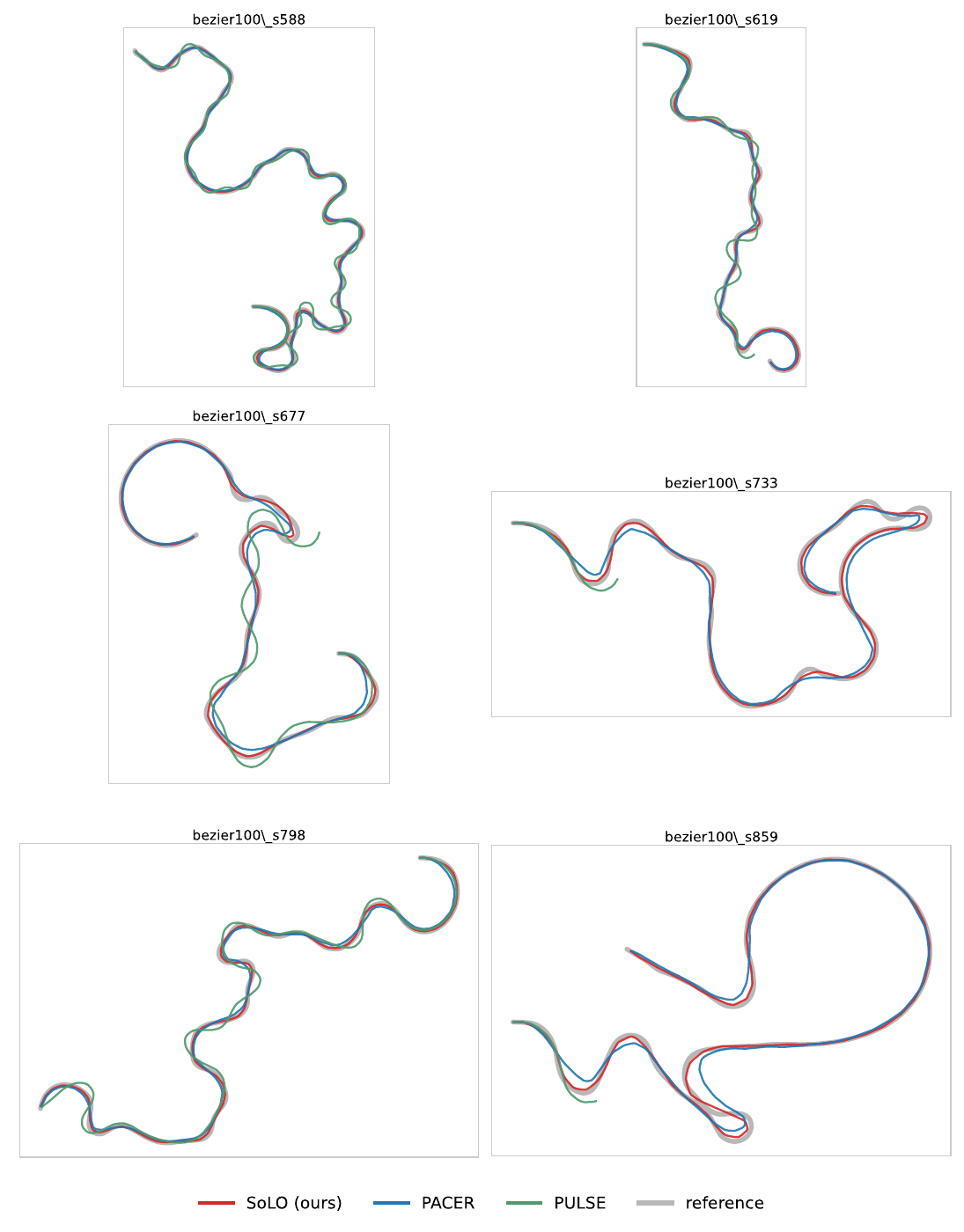}
\caption{\textbf{Procedural bezier courses (4/4)} at $V{=}3$\,m/s.}
\label{fig:gallery-bez4}
\end{figure*}

\fi

\end{document}